\documentclass[onefignum,onetabnum]{siamart251216}

\usepackage{lipsum}
\usepackage{amsfonts}
\usepackage{graphicx}
\usepackage{epstopdf}
\usepackage{algpseudocode}
\usepackage{enumitem}     
\usepackage{bm}           
\usepackage{mathrsfs}     
\usepackage{booktabs}     
\usepackage{placeins}     
\usepackage{mathtools}
\usepackage{float}
\usepackage[normalem]{ulem}

\ifpdf
  \DeclareGraphicsExtensions{.eps,.pdf,.png,.jpg}
\else
  \DeclareGraphicsExtensions{.eps}
\fi

\newcommand{\R}{\mathbb{R}}

\DeclareMathOperator*{\argmin}{arg\,min}

\newcommand{\by}{\bm{y}}

\newcommand{\calA}{{\mathcal{A}}}
\newcommand{\calB}{{\mathcal{B}}}
\newcommand{\calC}{{\mathcal{C}}}

\newcommand{\calE}{{\mathcal{E}}}
\newcommand{\calF}{{\mathcal{F}}}
\newcommand{\calG}{{\mathcal{G}}}
\newcommand{\calH}{{\mathcal{H}}}

\newcommand{\calN}{{\mathcal{N}}}

\newcommand{\calP}{{\mathcal{P}}}

\newcommand{\calS}{{\mathcal{S}}}
\newcommand{\calT}{{\mathcal{T}}}
\newcommand{\calU}{{\mathcal{U}}}

\newcommand{\scrC}{{\mathscr{C}}}

\newcommand{\scrE}{{\mathscr{E}}}

\newcommand{\bbX}{\mathbb{X}}
\newcommand{\bbY}{\mathbb{Y}}
\newcommand{\bbZ}{\mathbb{Z}}
\newcommand{\bbH}{\mathbb{H}}
\newcommand{\bbV}{\mathbb{V}}
\newcommand{\bbI}{\mathbb{I}}

\newcommand{\iid}{\stackrel{\text{i.i.d.}}{\sim}}
\newcommand{\E}{\mathbb{E}}
\newcommand{\HS}{\mathrm{HS}}
\newcommand{\Id}{\operatorname{Id}}

\newtheorem{assumption}[theorem]{Assumption}
\newtheorem{example}[theorem]{Example}
\newsiamremark{remark}{Remark}
\crefname{assumption}{assumption}{assumptions}
\Crefname{assumption}{Assumption}{Assumptions}

\crefname{example}{example}{examples}
\Crefname{example}{Example}{Examples}

\newcommand{\omap}{\calG}          
\newcommand{\omapnn}[1][\theta]{\widetilde{{\calG}}_{#1}}   
\newcommand{\dc}[1]{\mathsf{D}_{#1}^{\mathrm{c}}}
\newcommand{\qc}[1]{\mathsf{Q}_{#1}^{\mathrm{c}}}

\definecolor{darkred}{rgb}{.6,0,0}
\definecolor{darkblue}{rgb}{0,0,.7}
\definecolor{darkgreen}{rgb}{0,.7,0}

\newcommand{\PaperTitle}[1]{Derivative-Informed Operator Learning#1without Derivative Data}
\newcommand{\PaperAuthors}{L. Cao and D. Z. Huang}
\headers{Derivative-Informed Learning without Derivative Data}{\PaperAuthors}

\ifpdf
\hypersetup{
  pdftitle={\siampretitle\PaperTitle{ }},
  pdfauthor={\PaperAuthors}
}
\fi

\title{\PaperTitle{\\}\thanks{Submitted to the editors DATE.
\funding{The work of Daniel Zhengyu Huang was supported by the National Key R\&D Program of China under grant 2025YFA1018700, the National Natural Science Foundation of China under grants 62595771, 12471403, and 12288101, and the Fundamental Research Funds for the Central Universities of China. Huang also acknowledges computational support from the High-Performance Computing Platform of Peking University.}}}

\author{Lianghao Cao\thanks{Department of Computing and Mathematical Sciences, California Institute of Technology, Pasadena, CA 91125, USA (\email{lianghao@caltech.edu}).}
\and Daniel Zhengyu Huang\thanks{Corresponding author. Beijing International Center for Mathematical Research, Peking University, Beijing 100871, China.
  (\email{huangdz@bicmr.pku.edu.cn})}}

\usepackage{amsopn}

\makeatletter
\newcommand*{\addFileDependency}[1]{
  \typeout{(#1)}
  \@addtofilelist{#1}
  \IfFileExists{#1}{}{\typeout{No file #1.}}
}
\makeatother

\usepackage{tikz}
\usepackage{needspace}
\usepackage{docmute}
\usetikzlibrary{arrows.meta,calc,decorations.markings}
\definecolor{ink}{HTML}{1C3447}
\definecolor{slate}{HTML}{546D7B}
\definecolor{pale}{HTML}{A6B8C1}
\definecolor{sea}{HTML}{007779}
\definecolor{amber}{HTML}{B84A17}

\begin{document}

\maketitle

\begin{abstract}
Derivative-informed operator learning (DIOL) trains a cheap-to-evaluate surrogate to emulate both the outputs and input sensitivities of an expensive-to-evaluate target operator. Derivative supervision can improve training efficiency and the reliability of surrogate-driven solutions to downstream outer-loop problems. However, applying DIOL directly requires derivative data, which may be unavailable for black-box simulators or difficult to obtain when the target operator is only weakly differentiable. To address this limitation, we introduce a method for DIOL without derivative data. Our method samples groups of correlated inputs and then uses centered finite differences (FDs) of the corresponding target-operator evaluations to supervise directional-derivative learning. The stability of this approximation depends on how the correlated inputs are sampled. For example, naive additive perturbations can yield FDs with infinite second moments. For Gaussian inputs, we use Ornstein--Uhlenbeck transitions to ensure mean-square stability. We characterize the smoothing effect of centered FDs and establish the rate at which the empirical FD loss approaches the Sobolev objective as perturbations shrink and the training set grows. Furthermore, we extend this sampling strategy to non-Gaussian inputs generated from latent Gaussian variables. Our method is tested on an inverse problem constrained by a nonlinear reaction--diffusion equation and on a transonic airfoil shape optimization problem. Using the same number of target operator evaluations for training, we observe substantial gains over conventional, output-only training in both surrogate accuracy and in downstream surrogate-driven optimization. In particular, our method reduces simulation costs by $50\%$ for comparable inversion accuracy and by $75\%$ for comparable drag reduction.
\end{abstract}



\section{Introduction}\label{sec:introduction}
Let $\omap:\bbX\to\bbY$ denote an expensive-to-evaluate target operator between normed spaces $\bbX$ and $\bbY$, and let $\omapnn:\bbX\to\bbY$ be a cheap-to-evaluate surrogate operator with trainable parameter $\theta$. For example, $\omap$ may be an implicit map from the parameters of a mathematical model to its solution, and $\omapnn$ can be a projection-based reduced order model~\cite{chaturantabut2010nonlinear,schmid2010dynamic,peherstorfer2016data,little2026submesh}, a Gaussian process \cite{kennedy2001bayesian,williams2006gaussian,batlle2024kernel}, a random-feature model \cite{rahimi2007random,nelsen2021random,chen2022}, or a neural operator \cite{zhu2018bayesian,hesthaven2018non,khoo2019switchnet,lu2021learning,kovachki2023neural,huang2026cost}. When $\omap$ must be queried repeatedly, e.g., within a sampling, inference, design, or control task, it is advantageous to pay an upfront cost to find $\theta^{\dagger}$ such that $\omapnn[\theta^\dagger]\approx\omap$, and then use $\omapnn[\theta^\dagger]$ in place of $\omap$. Conventional operator learning minimizes the empirical output-only loss~\cite{kovachki2024operator}
\begin{equation}\label{eq:intro_value_empirical}
        \theta^{\dagger}\in\argmin_{\theta} \frac{1}{N}\sum_{i=1}^N \left\|\omap\left(x^{(i)}\right)-\omapnn\left(x^{(i)}\right)\right\|_{\bbY}^2,\qquad x^{(i)}\iid\rho,
\end{equation}
where $\rho$ is an input sampling distribution and $\|\cdot\|_{\bbY}$ is the output norm. 

However, when a surrogate is deployed in place of the target operator in inference and optimization problems, high accuracy in output predictions alone can be inadequate~\cite{cao2026lazydino}. For example, a surrogate may accurately predict the value of a downstream objective at sampled inputs while misrepresenting the overall optimization landscape, leading to large solution error~\cite[Figure~1]{yao2025difno}. Derivative-informed operator learning (DIOL) \cite{oleary2024dino,cao2025derivative, luo2026dimension} combines output and derivative supervision by minimizing the empirical DIOL loss
\begin{equation}\label{eq:intro_sobolev_empirical}
\begin{aligned}
        \theta^{\dagger}\in\argmin_{\theta}\frac{1}{N}\sum_{i=1}^N \Big(&\left\|\omap\left(x^{(i)}\right)-\omapnn\left(x^{(i)}\right)\right\|^2_{\bbY}\\
        &\quad+\lambda\left\|D\omap\left(x^{(i)}\right)-D\omapnn\left(x^{(i)}\right)\right\|^2\Big),\qquad x^{(i)}\iid\rho.
\end{aligned}
\end{equation}
Here, $D(\cdot)$ denotes the Fr\'echet derivative, and $\lambda>0$ balances the output and derivative terms in \cref{eq:intro_sobolev_empirical}. We specify the derivative norm in Section 2. This enhanced operator-learning method has gained substantial attention in recent years. Previous work establishes the approximation theory of DIOL~\cite{luo2026dimension,yao2025difno,defeo2026universal} and empirically verifies that it leads to significant efficiency and reliability improvements in surrogate training and surrogate-driven solutions to downstream outer-loop problems~\cite{luo2025optimization,cao2025derivative, cao2026lazydino,go2025accurate}. 

DIOL methods based on \eqref{eq:intro_sobolev_empirical} require derivative data $D\omap\left(x^{(i)}\right)$, typically obtained through automatic differentiation or by solving sensitivity equations. Consequently, these methods are not directly applicable to black-box simulators that provide only input--output evaluations. They also do not apply to target operators that are only weakly differentiable. Finite differences (FDs) based on small, random perturbations of input samples offer a way to approximate directional derivatives $D\omap(x)[v]$ using only evaluations of the target operators~\cite{duchi2015zeroth,nesterov2017random}. However, the stability of these approximations depends on how the perturbed inputs are sampled. Naive additive random perturbations may lead to FDs with infinite second moments \mbox{(\cref{ex:additive_integrability_failure})}. Thus, pointwise FD consistency alone does not ensure a stable approximation of the derivative loss.

In this work, we develop a training strategy that circumvents this issue while retaining the benefits of DIOL. We sample groups of correlated inputs and use centered FDs between paired samples within each group to supervise surrogate directional derivatives. For Gaussian inputs, we construct the groups using Ornstein--Uhlenbeck (OU) transitions and prove that the resulting FDs are stable in mean square and converge to weak directional derivatives. The method requires only evaluations of the target operator, so it is compatible with target operators that are black-box simulators or only weakly differentiable. We also extend the construction to non-Gaussian inputs through known transport maps from latent Gaussian variables.

\subsection{Contributions}
Our main contributions are threefold:
\begin{enumerate}[label=(\roman*)]
    \item 
    We propose a method for DIOL without derivative data. It uses target operator evaluations at groups of randomly sampled, correlated inputs for centered FD supervision instead of derivative supervision. The key techniques are OU transitions for perturbation sampling, FDs across sample pairs within each group, and the accommodation of a non-Gaussian sampling distribution via coupling with latent Gaussian variables.

    \item  
    For Gaussian inputs, we show that our proposed empirical FD loss~\eqref{eq:df_loss_mean} consistently approximates the Sobolev objective of DIOL under first-order Sobolev regularity. We characterize the smoothing effect of finite perturbations and quantify the approximation and sampling errors. With higher regularity, the root-mean-square error is $O(t+N^{-1/2})$ for OU time $t$ and $N$ independent groups. We verify these results in Lean~4~\cite{demoura2021lean} using Mathlib~\cite{mathlib2020}.

    \item  
    We evaluate our method on an inverse problem constrained by a nonlinear diffusion reaction equation and a transonic airfoil shape design problem. Comparisons with output-only neural operator training, using matched numbers of target operator evaluations, demonstrate gains in prediction and derivative accuracy and illustrate benefits for downstream inversion and design.
\end{enumerate}

\subsection{Organization}
\Cref{sec:preliminaries} introduces the mathematical setting
and discusses perturbation stability.
\Cref{sec:framework} presents the proposed method,
and \cref{sec:gaussian_analysis} establishes its theoretical
properties.
\Cref{sec:numerical} reports numerical results for an inverse
problem and airfoil shape optimization.
\Cref{sec:conclusion} concludes the paper.
The appendices provide proofs and additional details on
Sobolev derivatives.

\subsection{Related Work}
\label{sec:related}
In this subsection, we review related work on operator learning, derivative-informed operator learning, and Gaussian perturbations in function spaces.

\paragraph{Operator Learning} 
Operator-learning methods can be characterized by their architectures and learning objectives. A central goal is to formulate models as maps between function spaces, independent of the discretization choice \cite{kovachki2023neural,kovachki2024operator}. Neural operators parameterize such maps using neural networks, and their approximation properties have been studied extensively \cite{lanthaler2022error,kovachki2021universal,huang2024operator,schwab2026deep,cao2026operator,liu2026neural}. Prominent architectures include low-rank or reduced-basis constructions, such as PCA-Net~\cite{hesthaven2018non,bhattacharya2021model} and DeepONets~\cite{lu2021learning,jin2022mionet}. Another class uses parameterized integral kernels, as exemplified by the Fourier neural operator~\cite{li2021fourier,kovachki2023neural} and its variants for complex geometries \cite{li2023fourier,lingsch2023beyond,zeng2025point,han2026geometric}. Physics-informed learning can augment the empirical output-only loss in \cref{eq:intro_value_empirical} with terms that penalize residuals of the governing equations~\cite{raissi2019physics,wang2021learning,li2024physics,guo2022monte,gao2024failure}. 

\paragraph{Derivative-Informed Operator Learning} Using derivatives as training data predates operator learning, such as Sobolev training \cite{czarnecki2017sobolev} and derivative matching \cite{srinivas2018jacobian} for finite-dimensional neural networks. A separate line of work used gradients and Jacobians to identify low-dimensional input subspaces for high-dimensional parametric maps \cite{zahm2020gradient,oleary2022projected}. The derivative-informed neural operator (DINO) framework introduced joint training on the operator outputs and Jacobians and developed a reduced-basis formulation \cite{oleary2024dino}. The function-space formulation of DINO was first introduced in \cite{cao2025derivative} in the context of Bayesian inverse problems. Subsequent work extended derivative-informed training to DeepONets and Fourier neural operators \cite{qiu2024derivative,yao2025difno}. Recent work establishes approximation theory for reduced-basis and Fourier neural operators \cite{luo2026dimension, yao2025difno}  and for encoder--decoder architectures on Banach spaces~\cite{defeo2026universal}. DINO has since been successfully applied to accelerate downstream optimization and inference tasks \cite{luo2025optimization,cao2025derivative,cao2026lazydino,go2025accurate,go2025sequential}. Gai et al.~\cite{gai2026landweber} analyze how errors in directional derivatives affect preconditioned Landweber iteration for nonlinear inverse problems. These methods require derivative data for surrogate training. For PDEs with a known, differentiable residual, Yang, Lu, and Mou~\cite{yang2026sketched} avoid derivative data by enforcing the sensitivity equation along random input directions. Our method requires only evaluations of the target operator.

\paragraph{Gaussian Perturbations in Function Space} Our use of the OU transition is primarily inspired by the preconditioned Crank--Nicolson (pCN) MCMC proposal, which arises from a Crank--Nicolson discretization of an OU process and preserves a Gaussian reference measure \cite{cotter2013mcmc}. This property makes the pCN proposal effective regardless of state-space dimension, while the random walk proposal's effectiveness deteriorates as dimension increases \cite{hairer2014spectral}. OU processes and related Gaussian perturbations also underlie diffusion models formulated directly in function space \cite{kerrigan2023diffusion,pidstrigach2024infinite,lim2025score}, which is key to maintaining their effectiveness regardless of the data dimension.

\section{Preliminaries}\label{sec:preliminaries}
In this section, we first introduce the mathematical setting for quantifying derivative error using directional derivatives and defining the Sobolev objective for weakly differentiable operators. We then provide motivating examples that show how instability arises when using additive random perturbations for FD approximation.

\subsection{Measuring Derivative Error}\label{subsec:mathematical_setting}
Let $\bbX$ and $\bbY$ be separable real Hilbert spaces with inner products $\langle\cdot,\cdot\rangle_{\bbX}$ and $\langle\cdot,\cdot\rangle_{\bbY}$ and norms $\|\cdot\|_{\bbX}$ and $\|\cdot\|_{\bbY}$. Let $\rho$ be an input distribution on $\bbX$. Fix an input $x\in\bbX$ at which the target $\omap$ and surrogate $\omapnn$ are Fr\'echet differentiable. The derivatives $D\omap(x),D\omapnn(x):\bbX\to\bbY$ are bounded linear maps that give the first-order responses to input increments. When $\bbX$ and $\bbY$ are finite-dimensional, these responses are Jacobian--vector products. Write $\calE_{\theta}(x)\coloneqq D\omap(x)-D\omapnn(x)$ for the pointwise derivative error. In finite dimensions, its squared Frobenius norm is $\|\calE_{\theta}(x)\|^2_F\coloneqq\sum_k\|\calE_{\theta}(x)e_k\|_{\bbY}^2$ for any orthonormal basis $(e_k)$ of $\bbX$. In infinite dimensions, $\calE_{\theta}(x)$ is Hilbert--Schmidt if this sum is finite, in which case it equals the squared Hilbert--Schmidt norm $\|\calE_{\theta}(x)\|^2_{\HS(\bbX,\bbY)}$. This sum can diverge for bounded $\calE_{\theta}(x)$; for example, the scaled identity map is not Hilbert--Schmidt.

To define a finite norm for derivative error $\calE_{\theta}(x)$, we weight the input directions by choosing a Hilbert space $\bbH$ with a Hilbert--Schmidt embedding $\iota:\bbH\hookrightarrow\bbX$. We identify $\bbH$ with its image in $\bbX$, equipped with its own Hilbert norm. Derivative errors are measured along the images under $\iota$ of an orthonormal basis of $\bbH$. For a Fr\'echet differentiable map $\calF:\bbX\to\bbY$, define the derivative along $\bbH$ by $D_{\bbH}\calF(x)[h]\coloneqq D\calF(x)[\iota h]$. The corresponding derivative error is $\calE_{\theta}(x)\iota$, whose Hilbert--Schmidt norm is finite for every bounded $\calE_{\theta}(x)$, since $\|\calE_{\theta}(x)\iota\|_{\HS(\bbH,\bbY)} \leq \|\calE_{\theta}(x)\|_{\mathrm{op}}\|\iota\|_{\HS(\bbH,\bbX)}<\infty$.

To estimate the squared derivative error at an input $x\sim\rho$, we draw an independent direction $v$ from the Gaussian law $\gamma=\mathcal N(0,\iota\iota^*)$, where $\iota^*$ denotes the adjoint of the inclusion. Since $\iota$ is Hilbert--Schmidt, the covariance $\iota\iota^*$ has finite trace and $v$ takes values in $\bbX$. For any orthonormal basis $(h_k)$ of $\bbH$, the Gaussian second-moment identity~\cite[Proposition~3.18]{hairer2026stochastic} gives
\begin{equation}\label{eq:sobolev_derivative_objective}
\|\calE_{\theta}(x)\iota\|_{\HS(\bbH,\bbY)}^2
=\sum_k\|D_{\bbH}(\omap-\omapnn)(x)[h_k]\|_{\bbY}^2
=\E_{v\sim\gamma}\|D\omap(x)[v]-D\omapnn(x)[v]\|_{\bbY}^2.
\end{equation}
The squared discrepancy along a single random direction is therefore an unbiased estimate of the squared derivative error at $x$.

For Gaussian inputs $\rho=\mathcal N(m,\calC)$, a natural choice for $\bbH$ is the Cameron--Martin space of $\rho$~\cite[pp.~49--50]{bogachev1998gaussian}, $\bbH=\operatorname{Ran}(\calC^{1/2})$, $\|h\|_{\bbH}=\|\calC^{-1/2}h\|_{\bbX}$. Here $\calC^{-1/2}$ denotes the inverse of $\calC^{1/2}$ restricted to $(\ker\calC)^\perp$. The inclusion $\iota$ satisfies $\iota\iota^*=\calC$, so the corresponding Gaussian direction has law $\gamma=\mathcal N(0,\calC)$. Thus, averaging over $v$ in \cref{eq:sobolev_derivative_objective}
gives greater weight to derivative errors in directions with larger input variability.

\subsection{Weak Derivatives and the Sobolev Space}\label{subsec:weak_derivatives_objective}
To accommodate target operators that may lack a pointwise Fr\'echet derivative, we define weak derivatives by smooth approximation.  Let $\bbV$ be a separable Hilbert space and $1<p<\infty$. A measurable map $\calF:\bbX\to\bbV$ belongs to $L^p_\rho(\bbX;\bbV)$ if $\E_{x\sim\rho}\|\calF(x)\|_{\bbV}^p<\infty$. We identify maps that agree $\rho$-almost everywhere. To define the Sobolev space $H^{1}_{\rho,\iota}$, we require mean-square convergence of both the maps and their derivatives along $\bbH$. Specifically, $\calF\in H^{1}_{\rho,\iota}(\bbX;\bbY)$ if there are smooth cylindrical maps $\calF_n$, each depending on finitely many linear input coordinates~(\cref{subsec:sobolev_spaces}), and a map $\calB:\bbX\to\HS(\bbH,\bbY)$ such that
\begin{equation*}
\calF_n\to\calF\quad\text{in } L^2_\rho(\bbX;\bbY),
\qquad
D\calF_n\,\iota\to \calB\quad\text{in } L^2_\rho(\bbX;\HS(\bbH,\bbY)).
\end{equation*}
We assume that the limit $\calB$ is independent of the approximating sequence $\{\calF_n\}$ for a given $\calF$. This assumption, known as \emph{closability}, ensures that the weak derivative
$D_{\bbH}\calF\coloneqq \calB$ is well defined. It holds, in particular, when $\rho$ is Gaussian and $\bbH$ is its Cameron--Martin space~\cite[Proposition~5.2]{maas2010malliavin}. The squared Sobolev norm is then
\begin{equation*}
\|\calF\|_{H^1_{\rho,\iota}}^2
=\E_{x\sim\rho}\!\left[
\|\calF(x)\|_{\bbY}^2
+\|D_{\bbH}\calF(x)\|_{\HS(\bbH,\bbY)}^2
\right].
\end{equation*}
More generally, replacing $L^2_\rho$ by $L^p_\rho$ in both limits and assuming the same uniqueness gives $W^{1,p}_{\rho,\iota}$ for $1<p<\infty$. Requiring successive weak derivatives through order $k$ to be $p$-integrable gives $W^{k,p}_{\rho,\iota}$. We write $H^k_{\rho,\iota}=W^{k,2}_{\rho,\iota}$.

We next extend the Gaussian second-moment identity
~\eqref{eq:sobolev_derivative_objective} to weakly differentiable operators. Let $x\sim\rho$ and $v\sim\gamma=\mathcal N(0,\iota\iota^*)$ be independent. Since $v$ need not belong to $\bbH$, the weak derivative $D_{\bbH}\calF(x)$ cannot, in general, be applied directly to $v$. However, each smooth approximant $\calF_n$ is Fr\'echet differentiable along every direction in $\bbX$. For $\calF\in H^1_{\rho,\iota}$, we therefore define the weak directional derivative using the same approximating sequence,
\begin{equation*}
\partial_v\calF(x)\coloneqq\lim_{n\to\infty}D\calF_n(x)[v]
\qquad\text{in }L^2_{\rho\otimes\gamma}(\bbX\times\bbX;\bbY).
\end{equation*}
By \cref{eq:sobolev_derivative_objective} applied to $\calF_n-\calF_m$, convergence of $D\calF_n\,\iota$ makes $D\calF_n(x)[v]$ a Cauchy sequence in mean square over $(x,v)$. \Cref{lem:gaussian_representation} shows that the limit is independent of the sequence and satisfies
\begin{equation}
\label{eq:Gauss_2nd}
\E_{x\sim\rho}\|D_{\bbH}\calF(x)\|_{\HS(\bbH,\bbY)}^2
=\E_{(x,v)\sim\rho\otimes\gamma}\|\partial_v\calF(x)\|_{\bbY}^2.
\end{equation}
If $\calF$ satisfies the compatibility~\cref{ass:evaluated_derivatives}, then $\partial_v\calF(x)=D\calF(x)[v]$ almost surely.

For $\omap,\omapnn\in H^1_{\rho,\iota}$, we consider two population objectives. The output-only objective $L_{\mathrm{value}}$ measures the expected squared output error. The Sobolev objective $L_{\mathrm{Sobolev}}$ for DIOL adds the expected squared derivative error with weight $\lambda>0$. 
\begin{align}
L_{\mathrm{value}}(\theta)
&=
\E_{x\sim\rho}
\|\omap(x)-\omapnn(x)\|_{\bbY}^2,
\label{eq:value_objective}\\
L_{\mathrm{Sobolev}}(\theta;\lambda)
&=
L_{\mathrm{value}}(\theta)
+
\lambda\E_{x\sim\rho}
\|D_{\bbH}(\omap-\omapnn)(x)\|_{\HS(\bbH,\bbY)}^2, \label{eq:sobolev_objective} \\
&=L_{\mathrm{value}}(\theta)
+\lambda\E_{(x,v)\sim\rho\otimes\gamma}
\|\partial_v\omap(x)-\partial_v\omapnn(x)\|_{\bbY}^2.\label{eq:sobolev_objective_directional}
\end{align}
The last equality follows by applying  \cref{eq:Gauss_2nd} to $\omap-\omapnn$.
The empirical output-only loss in \cref{eq:intro_value_empirical} estimates $L_{\mathrm{value}}$. When both operators satisfy \cref{ass:evaluated_derivatives} and we measure derivative error as in \cref{eq:sobolev_derivative_objective}, the empirical DIOL loss in \cref{eq:intro_sobolev_empirical} estimates $L_{\mathrm{Sobolev}}$. For $\lambda=1$, the Sobolev objective is the squared Sobolev error $\|\omap-\omapnn\|_{H^1_{\rho,\iota}}^2$. The directional representation \eqref{eq:sobolev_objective_directional} suggests approximating $\partial_v\omap(x)$ in mean square by a finite difference of evaluations of $\omap$.

\subsection{Failure of Naive Additive Perturbations}\label{subsec:motivating_examples}
Let $\rho=\gamma=\mathcal{N}(0,\calC)$ and $x\sim\rho$ and $v\sim\gamma$ be independent. Using a naive additive perturbation $x\pm tv$ with a perturbation size $t>0$, the centered FD approximation to the weak directional derivative $\partial_v\omap(x)$ of $\omap\in H^1_{\rho,\iota}$ is
\begin{equation*}
\dc{t}\omap(x,v)\coloneqq \frac{\omap(x+tv)-\omap(x-tv)}{2t}.
\end{equation*}
At points of Fr\'echet differentiability, $\dc{t}\omap(x,v)$ converges to $D\omap(x)[v]$ as $t\downarrow0$. The perturbed inputs $x\pm tv$ have law $\mathcal N(0,(1+t^2)\calC)$. In both examples we provide below, the centered FD converges almost surely to $\partial_v\omap(x)$, yet its second moment is unbounded as $t\downarrow0$.

\begin{example}[Infinite second moment]\label{ex:additive_integrability_failure}
Take $\bbX=\bbY=\mathbb R$ and $\calC=1$. For $a>0$, consider the map
\begin{equation*}
\omap(x)=\exp\left(\frac{x^2}{4}-a\sqrt{1+x^2}\right).
\end{equation*}
Since $\omap(x)^2e^{-x^2/2}=e^{-2a\sqrt{1+x^2}}$ and $\omap'(x)=(x/2-ax/\sqrt{1+x^2})\omap(x)$, both $\omap$ and $\omap'$ belong to $L^2_\rho$. Hence $\omap\in H^1_{\rho,\iota}$. The perturbed Gaussian law gives more weight to the tails, where $\omap$ grows rapidly. Indeed, for $t>0$ and $v>2a/t$,
\begin{equation*}
|\dc{t}\omap(x,v)|^2 e^{-x^2/2}
=\exp\bigl((tv-2a)x+O(1)\bigr)\longrightarrow\infty
\qquad \text{as }x\to\infty.
\end{equation*}
Since these derivative directions have positive probability, the centered FD has infinite second moment for every $t>0$.
\end{example}

If $\omap$ is bounded on $\bbX$, $\dc{t}\omap(x,v)$ has a finite second moment for each $t>0$, yet the following example shows that this moment can still diverge as $t\downarrow0$.

\begin{example}[Lack of stability in infinite dimensions]\label{ex:additive_infinite_instability}
For $\bbX=L^2(0,1)$ and $\bbY=\mathbb{R}$, choose $\calC$ with an orthonormal eigenbasis $(e_k)$ and eigenvalues $\sigma_k=2^{-k}$. Denote $x_k=\langle x,e_k\rangle_{\bbX}$ for the $k$th coefficient of $x\in\bbX$. Define the bounded map
\begin{equation*}
\omap(x)=
\begin{cases}
0, & \displaystyle\text{if }\lim_{n\to\infty}\frac1n\sum_{k=1}^n\frac{x_k^2}{\sigma_k}=1,\\[5pt]
\operatorname{sgn}(x_1), & \text{otherwise}.
\end{cases}
\end{equation*}
By the strong law of large numbers, $\omap(x)=0$ for $\rho$-almost every $x$. Thus $\omap\in H^1_{\rho,\iota}$ with zero weak derivative. Substituting $x\pm tv$ into the sum gives a limit of $1+t^2$ almost surely for every $t>0$. Therefore $\omap(x\pm tv)=\operatorname{sgn}(x_1\pm tv_1)$. When $|x_1|<t|v_1|$, these signs differ, and the centered FD has magnitude $1/t$. Its second moment is
\begin{equation*}
\E_{(x,v)\sim\rho\otimes\gamma}|\dc{t}\omap(x,v)|^2
=\frac{\mathbb P(|x_1|<t|v_1|)}{t^2}
=\frac{2\arctan t}{\pi t^2}\sim\frac{2}{\pi t}\qquad \text{as } t\downarrow0.
\end{equation*}
Since $x_1\ne0$ almost surely, the two signs agree for all sufficiently small $t$. The centered FD therefore converges to zero almost surely even as its second moment diverges.
\end{example}

\section{Methodology}\label{sec:framework}

In the examples of \cref{subsec:motivating_examples}, the endpoints of the FD have distributions that change with the perturbation scale $t$, creating instability in the centered FD. We therefore seek a robust method that keeps both endpoints distributed according to $\rho$ at any $t>0$. When $\rho$ is Gaussian, this can be achieved by using the Ornstein--Uhlenbeck (OU) transition. In subsection 3.1, we introduce the centered FD based on the OU transition. In subsection 3.2, we use it to design our data generation and training strategy for DIOL without derivative data. In subsection 3.3, we extend this strategy to non-Gaussian inputs and provide a summary of the resulting algorithm.

\subsection{Finite Differences via the Ornstein--Uhlenbeck Transition}\label{sec:gaussian_construction}
Let $\rho=\mathcal N(m,\calC)$ and $\gamma=\mathcal N(0,\calC)$. Starting from $u_0\sim\rho$, the Ornstein--Uhlenbeck~(OU) transition over time $t>0$ is given by
\begin{equation*}
u_t\mid u_0\sim\mathcal N\left(m+e^{-t}(u_0-m),\,(1-e^{-2t})\calC\right).
\end{equation*}
The transition preserves the input distribution $\rho$, so that $u_t\sim\rho$ for every $t>0$.

To construct a centered finite difference, we draw two conditionally independent samples $x_t^-$ and $x_t^+$ from the OU transition given the same initial state $u_0$. Both endpoints have law $\rho$, and
$\operatorname{Cov}(x_t^-,x_t^+)=e^{-2t}\calC$.
Hence
\begin{equation*}
    v\coloneqq \frac{x_t^+-x_t^-}{h_t}\sim\gamma,
\qquad
h_t=\sqrt{2(1-e^{-2t})}.
\end{equation*}
In particular, $v$ is independent of $t$. The endpoints approach each other in mean square, since $\E\|x_t^+-x_t^-\|_{\bbX}^2 =h_t^2\operatorname{tr}(\calC)\longrightarrow0$ as $t\downarrow0$. However, the arithmetic midpoint has a contracted Gaussian law:
\begin{equation*}
     \bar x_t\coloneqq \frac{x_t^++x_t^-}{2}
\sim\mathcal N(m,q_t^2\calC),
\qquad
q_t=\sqrt{\frac{1+e^{-2t}}2}=\sqrt{1-\frac{h_t^2}{4}}.
\end{equation*}
To evaluate surrogate derivatives under the original input law, we use the rescaled midpoint whose law is $\rho$ and is independent of $t$ as the linearization point:
\begin{equation}
     \hat x = m + \frac{\bar{x}_t - m}{q_t}~\sim \rho
\end{equation}
The rescaled midpoint $\hat{x}$ and the normalized difference $v$ are jointly Gaussian with zero cross-covariance. Hence they are independent, and $(\hat{x},v)\sim\rho\otimes\gamma$.

The following lemma establishes the mean-square stability and convergence of the OU-based centered finite differences, in contrast to the instability of naive additive perturbations illustrated in \cref{subsec:motivating_examples}. To state the lemma, we exploit the fact that the joint law of $(\hat{x},v)$ is independent of $t$. We can therefore use a single pair of independent random variables $x\sim\rho$ and $v\sim\gamma$ to represent the two endpoints in distribution for each $t>0$. The proof is given in \cref{app:proof_ou_consistency}.
\begin{lemma}[Stability and convergence of centered finite differences]\label{lem:ou_consistency}
Let $\bbH$ be the Cameron--Martin space of $\rho=\calN(m,\calC)$, and let $x\sim\rho$ and $v\sim\gamma$ be independent. For $t >0$, define the midpoint and endpoints by
\begin{equation}\label{eq:centered_pair_law}
\bar x_t(x)=m+q_t(x-m),\qquad x_t^\pm(x,v)=\bar x_t\pm\tfrac12 h_t v.
\end{equation}
For $\calG\in H^1_{\rho,\iota}(\bbX;\bbY)$, the centered FD
\begin{equation}\label{eq:centered_pair_fd}
(\qc{t}\calG)(x,v)\coloneqq\frac{\calG(x_t^+(x,v))-\calG(x_t^-(x,v))}{h_t},
\end{equation}
satisfies the uniform bound
\begin{equation}\label{eq:main_pair_stability}
    \E_{(x,v)\sim\rho\otimes\gamma}\|(\qc{t}\calG)(x,v)\|_{\bbY}^2\leq \E_{x\sim\rho}\|D_{\bbH}\calG(x)\|_{\HS(\bbH,\bbY)}^2 .
\end{equation}
Moreover, as $t\downarrow0$, 
\begin{equation}\label{eq:centered_target_limit}
(\qc{t}\calG)(x,v)\longrightarrow\partial_v\calG(x)\qquad\text{in } L^2_{\rho\otimes\gamma}(\bbX\times \bbX;\bbY).
\end{equation}
The $L^2$ convergence rate is $O(h_t)$ for $\calG\in H^2_{\rho,\iota}$ and $O(h_t^2)$ for $\calG\in H^3_{\rho,\iota}$.
\end{lemma}

\begin{remark}[Second-order accuracy at the rescaled midpoint]
Although the linearization point $x$ differs from the arithmetic midpoint $\bar x_t$, second-order accuracy is preserved. To see this, consider the curve $\eta(s)=m+\cos(s)(x-m)+\sin(s)v$. Then $\eta(0)=x$, $\eta'(0)=v$, and $\eta(\pm\alpha_t)=x_t^\pm$, where $\alpha_t=\arcsin(h_t/2)$. For smooth $\calG$, setting $g=\calG\circ\eta$ gives
\begin{equation*}
(\qc{t}\calG)(x,v)
=\frac{\alpha_t}{\sin\alpha_t}
\frac{g(\alpha_t)-g(-\alpha_t)}{2\alpha_t}
=D\calG(x)[v]+O(h_t^2),
\end{equation*}
since the centered difference is second-order accurate and $\alpha_t/\sin\alpha_t=1+O(h_t^2)$. \Cref{app:fd_convergence} gives the mean-square bound for $\omap\in H^3_{\rho,\iota}$.
\hfill$\diamond$
\end{remark}

\subsection{Data Generation and Training Strategy}\label{subsec:pairwise_training}
\begin{figure}[htbp]
    \centering
\resizebox{0.8\linewidth}{!}{%
\begin{tikzpicture}[
  x=1pt,y=1pt,font=\small,text=ink,line cap=round,line join=round,
  every node/.style={inner sep=1.4pt},
  heading/.style={anchor=west,font=\sffamily\bfseries\small,inner sep=0pt},
  key/.style={font=\sffamily\footnotesize,anchor=west,inner sep=0pt},
  endpoint/.style={circle,fill=sea,draw=white,line width=.7pt,minimum size=6.7pt,inner sep=0pt},
  sampling/.style={draw=slate,line width=.8pt,dash pattern=on 2pt off 2pt,
    shorten <=5pt,shorten >=5pt,-{Stealth[length=4.7pt,width=4.1pt]}},
  chord/.style={draw=sea,line width=1.35pt},
  tangent/.style={draw=amber,line width=1.2pt,-{Stealth[length=5.8pt,width=5pt]}}
]

\coordinate (A) at (24,118);
\coordinate (B) at (143,133);
\coordinate (C) at (59,40);
\coordinate (base) at (74,98);
\draw[pale,line width=.85pt] (A)--(C)--(B);
\draw[chord] (A)--(B);
\foreach \p in {A,B,C}{\draw[sampling] (base)--(\p);}
\node[endpoint,label={[text=ink]above left:$x^{(i,1)}$}] at (A) {};
\node[endpoint,label={[text=ink]right:$x^{(i,2)}$}] at (B) {};
\node[endpoint,label={[text=ink]left:$x^{(i,3)}$}] at (C) {};
\draw[ink,fill=white,line width=1pt] (base) circle[radius=3.1pt];
\node[anchor=north west] at (77,97) {$x^{(i)}$};
\draw[ink,fill=white,line width=.95pt] (8,20) circle[radius=2.7pt];
\node[key] at (15,20) {Base input};
\node[endpoint] at (82,20) {};
\node[key] at (89,20) {Labeled input};

\pgfmathsetmacro{\q}{.77}
\pgfmathsetmacro{\ang}{acos(\q)}
\pgfmathsetmacro{\sine}{sqrt(1-\q*\q)}
\coordinate (m) at (224,40);
\coordinate (xhat) at (271,128);
\coordinate (barx) at ($(m)!\q!(xhat)$);
\coordinate (v) at (88,11.1);
\coordinate (minus) at ($(barx)-\sine*(v)$);
\coordinate (plus) at ($(barx)+\sine*(v)$);
\draw[slate!80,line width=.75pt,dash pattern=on 2.3pt off 2pt] (m)--(barx);
\draw[sea!12,fill=sea!6,line width=0pt]
  plot[domain=-\ang:\ang,samples=61,variable=\s]
  ({224+47*cos(\s)+88*sin(\s)},{40+88*cos(\s)+11.1*sin(\s)}) --cycle;
\draw[slate!90,line width=.9pt]
  plot[domain=-\ang:\ang,samples=61,variable=\s]
  ({224+47*cos(\s)+88*sin(\s)},{40+88*cos(\s)+11.1*sin(\s)});
\draw[chord,postaction={decorate},decoration={markings,
  mark=at position .855 with {\arrow{Stealth[length=5.5pt,width=5pt]}}}]
  (minus)--(plus);
\draw[tangent,shorten <=3pt,shorten >=4.8pt] (barx)--(xhat);
\draw[tangent] (xhat)--($(xhat)+(v)$);
\fill[ink] (m) circle[radius=1.8pt];
\node[below left] at (m) {$m$};
\node[endpoint,label={below left:$x^{(i,1)}$}] at (minus) {};
\node[endpoint,label={below right:$x^{(i,2)}$}] at (plus) {};
\draw[draw=slate,fill=white,line width=.95pt] (barx) ++(-2.4,-2.4) rectangle ++(4.8,4.8);
\node[anchor=north west] at ($(barx)+(2,-3)$) {$\bar x$};
\draw[amber,fill=amber,rotate around={45:(xhat)}] (xhat) ++(-2.3,-2.3) rectangle ++(4.6,4.6);
\node[above,text=amber] at ($(xhat)+(-1,4)$) {$\hat x$};
\node[text=sea] at (305,88) {$x^{(i,2)}-x^{(i,1)}=h_t v$};
\node[above,text=amber] at ($(xhat)+(.85*88, .85*11.1+2)$) {$v$};
\node[text=slate] at (225,128) {$\eta(s)$};
\node at (300,57) {$\displaystyle\hat x=m+\frac{\bar x-m}{q_t}$};
\node at (277,20) {$(\hat x,v)\sim\rho\otimes\gamma$};
\end{tikzpicture}
}
\caption{Schematic of the OU sampling procedure.
(a) A group of $M=3$ inputs generated from a common base input $x^{(i)}$.
(b) The rescaled midpoint $\hat{x}$ for the pair $(x^{(i,1)},x^{(i,2)})$.}
    \label{fig:schematic}
\end{figure}
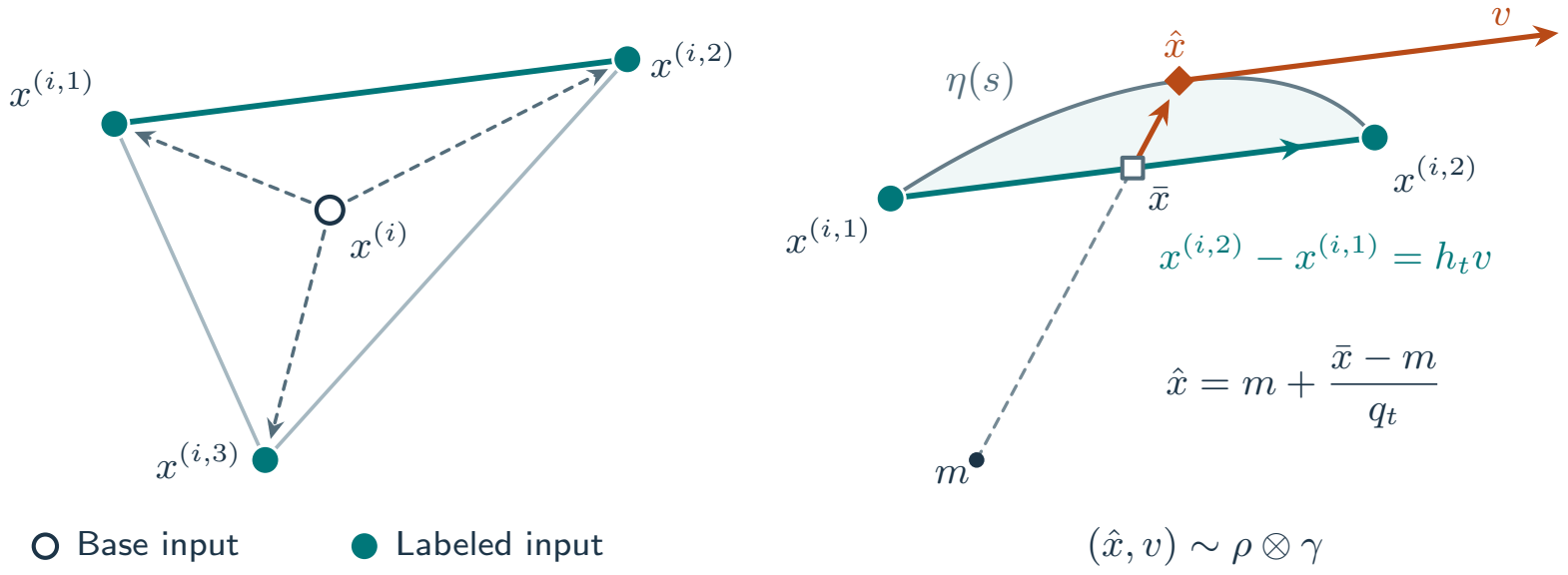

We now use OU-based centered FDs to develop a data generation and training strategy for DIOL without target derivative data. Each centered FD in \cref{eq:centered_pair_fd} requires two evaluations of $\omap$. To reduce the cost of data generation, we reuse target evaluations across multiple FDs by generating groups of $M\geq2$ inputs from a common base. Within each group, $M$ target evaluations yield $M(M-1)/2$ centered FDs, one for each pair of inputs. \Cref{fig:schematic} illustrates the construction for $M=3$.

For each group $i$, draw a base input $x^{(i)}\sim\rho$ and $M$ perturbations $w^{(i,j)}\sim\gamma$, all independently. An OU transition with size $t>0$ from $x^{(i)}$ gives the $j$th input sample
\begin{equation}\label{eq:ou_group}
x^{(i,j)}=m+e^{-t}(x^{(i)}-m)+\frac{h_t}{\sqrt{2}}\,w^{(i,j)},\qquad j=1,\ldots,M.
\end{equation}
For each pair $(j,k)\in \scrE_M$, where $\scrE_M=\{(j,k):1\leq j<k\leq M\}$ is the index set, the midpoints, derivative directions, and linearization points are given by
\begin{equation*}
\bar x^{(i, j,k)}=\frac{x^{(i,j)}+x^{(i,k)}}{2},
\quad
v^{(i, j,k)}=\frac{x^{(i,k)}-x^{(i,j)}}{h_t},\quad \hat{x}^{(i,j,k)} = m+\frac{\bar x^{(i, j,k)}-m}{q_t}.
\end{equation*}
In particular, we have $v^{(i,j,k)}\sim\gamma$ and $\hat{x}^{(i,j,k)}\sim\rho$, with $\hat{x}^{(i,j,k)}$ and $v^{(i,j,k)}$ independent. Moreover, we have the following correspondence to the endpoints formulated in \cref{eq:centered_pair_law}:
\begin{equation*}
    \begin{gathered}
 x^{(i,j)} = x^-_t(\hat{x}^{(i,j,k)}, v^{(i, j,k)}),\qquad
 x^{(i,k)} = x^+_t(\hat{x}^{(i,j,k)}, v^{(i, j,k)}),
\end{gathered}
\end{equation*}
Therefore, each pair $(x^{(i,j)},x^{(i,k)})$ can be used as endpoints in the evaluation of $\qc{t}\calG(\hat{x}^{(i,j,k)},v^{(i,j,k)})$ and inherit its properties established in \cref{lem:ou_consistency}.

For group $i$, we evaluate $y^{(i,j)}=\omap(x^{(i,j)})$ at each of the $M$ inputs. The output term averages the squared prediction errors over these inputs. The derivative term averages the squared discrepancies between the $K_M=M(M-1)/2$ centered FDs and the corresponding directional derivatives of the surrogate. Together these terms give the group loss
\begin{equation}\label{eq:df_loss_pointwise}
\begin{aligned}
\widehat \ell_{t,M}^{(i)}(\theta;\lambda)
={}&\frac{1}{M}\sum_{j=1}^{M}\|y^{(i,j)}-\omapnn(x^{(i,j)})\|_{\bbY}^2\\
&+\frac{\lambda}{K_M}\sum_{(j,k)\in\scrE_M}
\left\|\frac{y^{(i,k)}-y^{(i,j)}}{h_t}-D\omapnn(\hat{x}^{(i,j,k)})[v^{(i,j,k)}]\right\|_{\bbY}^2 .
\end{aligned}
\end{equation}
Here $\lambda>0$ weights the derivative term. The FDs within a group are generally dependent because pairs can share evaluations of $\omap$. Averaging the group losses over $N$ independent groups gives the empirical FD loss
\begin{equation}\label{eq:df_loss_mean}
\widehat L_{t,N,M}(\theta;\lambda)
=\frac{1}{N}\sum_{i=1}^N\widehat \ell_{t,M}^{(i)}(\theta;\lambda).
\end{equation}

\begin{remark}[Variants of the training loss]\label{rem:training_loss_variants}
In the squared relative loss, we normalize each squared error by the squared norm of the corresponding output or output increment, with a small constant $\epsilon>0$ added to the denominator. For group $i$, this gives
\begin{align}\label{eq:relative_group_loss}
\ell^{(i)}_{t,M,\mathrm{rel}}(\theta;\lambda,\epsilon)
={}&\frac{1}{M}\sum_{j=1}^M
\frac{\|y^{(i,j)}-\omapnn(x^{(i,j)})\|_{\bbY}^2}{\|y^{(i,j)}\|_{\bbY}^2+\epsilon}\nonumber\\
&+\frac{\lambda}{K_M}\sum_{(j,k)\in\scrE_M}
\frac{\|y^{(i,k)}-y^{(i,j)}-D\omapnn(\hat{x}^{(i,j,k)})[x^{(i,k)} - x^{(i,j)}]\|_{\bbY}^2}
     {\|y^{(i,k)}-y^{(i,j)}\|_{\bbY}^2+\epsilon}.
\end{align}
We average over groups as in \cref{eq:df_loss_mean}. In \cref{sec:numerical}, we use an unsquared relative loss.  A systematic comparison is left for future work.
\hfill$\diamond$
\end{remark}

\subsection{Extension to Non-Gaussian Input Distributions}\label{sec:transport_extension}

We construct the group loss for non-Gaussian inputs in a latent Gaussian space. Suppose that $\rho=\calT_\#\mu$, where $\mu=\calN(m,\calC)$ is a Gaussian law on a separable Hilbert space $\bbZ$ and $\calT:\bbZ\to\bbX$ is a known transport map. Here, the dimension of $\bbZ$ can be different from $\bbX$. If $z\sim\mu$, then $x=\calT(z)\sim\rho$. We apply DIOL in the latent space to learn the target operator $\omap\circ\calT$ with the surrogate $\omapnn\circ\calT$, keeping $\calT$ fixed and training only $\theta$.

Since the input to both operators is Gaussian, we can use the sampling strategy of \cref{subsec:pairwise_training} in $\bbZ$. For each group $i$, draw $z^{(i)}\sim\mu$ and $w^{(i,1)},\ldots,w^{(i,M)}\sim\mathcal N(0,\calC)$ independently and set
\begin{equation}\label{eq:transport_ou_group}
z^{(i,j)}=m+e^{-t}(z^{(i)}-m)+\frac{h_t}{\sqrt{2}}\,w^{(i,j)},\qquad x^{(i,j)}=\calT(z^{(i,j)}),\qquad j=1,\ldots,M.
\end{equation}
Each latent sample $z^{(i,j)}$ has law $\mu$, so each observed input $x^{(i,j)}$ has law $\rho$. At $z^{(i,j)}$, the label is $y^{(i,j)}=(\omap\circ\calT)(z^{(i,j)})=\omap(x^{(i,j)})$, and the surrogate predicts $\omapnn(x^{(i,j)})$.

For each pair $(j,k)\in \scrE_M$, let $\bar z^{(i,j,k)}=(z^{(i,j)}+z^{(i,k)})/2$ be its latent midpoint. As in \cref{subsec:pairwise_training}, the latent linearization point and direction are
\begin{equation*}
\hat{z}^{(i,j,k)}=m+\frac{\bar z^{(i,j,k)}-m}{q_t},\qquad
u^{(i,j,k)}=\frac{z^{(i,k)}-z^{(i,j)}}{h_t}.
\end{equation*}
Then $\hat z^{(i,j,k)}\sim\mu$ and
$u^{(i,j,k)}\sim\calN(0,\calC)$ are independent.
Consequently, the observed linearization point
$\hat x^{(i,j,k)}=\calT(\hat z^{(i,j,k)})$ has law $\rho$.
We compare the centered FD $(y^{(i,k)}-y^{(i,j)})/h_t$
of $\omap\circ\calT$ with the directional derivative of
$\omapnn\circ\calT$ along the same latent direction. For a differentiable transport, the chain rule gives
\begin{equation*}
D(\omapnn\circ\calT)(\hat{z}^{(i,j,k)})[u^{(i,j,k)}]=D\omapnn(\hat{x}^{(i,j,k)})[v^{(i,j,k)}],\qquad v^{(i,j,k)}=D\calT(\hat{z}^{(i,j,k)})[u^{(i,j,k)}].
\end{equation*}
We can therefore evaluate the group loss \eqref{eq:df_loss_pointwise} for the composite operators $\omap\circ\calT$ and $\omapnn\circ\calT$ using the directional derivative of $\omapnn$ along the
transported direction $v^{(i,j,k)}$.

In Algorithm~\ref{alg:ou_training}, we summarize the data generation and training strategy for DIOL without derivative data.

\begin{remark}
When $D\calT$ is  unavailable, we can approximate the directional derivative of the composite surrogate using the chord between the observed inputs,
\begin{equation}\label{eq:transport_fd_direction}
D(\omapnn\circ\calT)(\hat{z}^{(i,j,k)})[u^{(i,j,k)}]\approx D\omapnn(\hat{x}^{(i,j,k)})[\frac{x^{(i,k)} - x^{(i,j)}}{h_t}]
\end{equation}
This approximation is exact for affine transport maps. 
\hfill$\diamond$
\end{remark}

\begin{algorithm}[!htbp]
\caption{Derivative-informed training without derivative data}\label{alg:ou_training}
\begin{algorithmic}[1]
\Require Target operator $\omap:\bbX\to\bbY$, differentiable surrogate $\omapnn:\bbX\to\bbY$, and output norm $\|\cdot\|_{\bbY}$.
\Require Gaussian law $\mu=\mathcal N(m,\calC)$ and a
differentiable transport map $\calT$ satisfying
$\calT_\#\mu=\rho$, with computable directional derivatives
$D\calT(z)[u]$ (use $\calT=\Id$ if $\rho=\mu$).
\Require $N\geq1$ groups, $M\geq2$ samples per group, perturbation size $t>0$, and weight $\lambda>0$ on the derivative term.
\Statex \textbf{Data generation}
\State Set $h_t\gets\sqrt{2(1-e^{-2t})}$ and $q_t\gets\sqrt{1-h_t^2/4}$.
\For{$i=1,\ldots,N$}
    \State Draw an independent base input $z^{(i)}\sim\mu$.
    \For{$j=1,\ldots,M$}
        \State Draw an independent perturbation $w^{(i,j)}\sim\mathcal N(0,\calC)$.
        \State Set $z^{(i,j)}\gets m+e^{-t}(z^{(i)}-m)+(h_t/\sqrt{2})\,w^{(i,j)}$.
        \State Store the input $x^{(i,j)}\gets\calT(z^{(i,j)})$ and output $y^{(i,j)}\gets\omap(x^{(i,j)})$.
    \EndFor
    \For{$1\leq j<k\leq M$}
        \State Compute the latent midpoint $\bar z^{(i,j,k)}\gets(z^{(i,j)}+z^{(i,k)})/2$.
        \State Set $\hat{z}^{(i,j,k)}\gets m+(\bar z^{(i,j,k)}-m)/q_t$.
        \State Store the linearization point $\hat{x}^{(i,j,k)}\gets\calT(\hat{z}^{(i,j,k)})$.
        \State Set $u^{(i,j,k)}\gets(z^{(i,k)}-z^{(i,j)})/h_t$.
        \State Store $v^{(i,j,k)}\gets D\calT(\hat{z}^{(i,j,k)})[u^{(i,j,k)}]$.
    \EndFor
\EndFor
\Statex \textbf{Training on the stored data}
\State Initialize $\theta$.
\Repeat
    \State Update $\theta$ using the gradient of the empirical FD loss \eqref{eq:df_loss_mean} or a variant from \cref{rem:training_loss_variants}.
\Until{the stopping criterion is met}
\State \Return the trained surrogate $\omapnn$.
\end{algorithmic}
\end{algorithm}

\section{Theory}\label{sec:gaussian_analysis}
We analyze how accurately the empirical FD loss $\widehat L_{t,N,M}$ in \cref{eq:df_loss_mean} approximates the Sobolev objective $L_{\mathrm{Sobolev}}$ in \cref{eq:sobolev_objective} for a fixed surrogate. We first establish consistency, then characterize the smoothing effect of centered FDs at fixed $t>0$ and derive error bounds in terms of the OU time $t$ and the number of independent groups $N$.

Throughout this section, let $\rho=\mathcal N(m,\calC)$ and $\gamma=\mathcal N(0,\calC)$, and let $\bbH$ be the Cameron--Martin space of $\rho$ with inclusion $\iota$. We assume that $\omap,\omapnn\in H^1_{\rho,\iota}$ and that the surrogate operator $\omapnn$ also satisfies the compatibility \cref{ass:evaluated_derivatives}. By \cref{lem:gaussian_representation}, $D\omapnn(x)[v]=\partial_v\omapnn(x)$, $(\rho\otimes\gamma)\text{-almost everywhere}$. Since $(\hat{x}^{(i,j,k)},v^{(i,j,k)})\sim\rho\otimes\gamma$, this identity allows us to replace the classical directional derivative in \cref{eq:df_loss_pointwise} by its weak counterpart almost surely.

\subsection{Consistency}\label{ssec:consistency}

For $t>0$, we replace $\partial_v\omap(x)$ in the directional representation \eqref{eq:sobolev_objective_directional} of the Sobolev objective by the centered FD $(\qc{t}\omap)(x,v)$. This gives the population FD objective
\begin{equation}\label{eq:df_pop_objective}
L_t(\theta;\lambda)
\coloneqq L_{\mathrm{value}}(\theta)
+\lambda\E_{(x,v)\sim\rho\otimes\gamma}
\bigl\|(\qc{t}\omap)(x,v)
-\partial_v\omapnn(x)\bigr\|_{\bbY}^2.
\end{equation}

\begin{samepage}
\begin{theorem}[Consistency]\label{thm:general_consistency}
Fix $\theta$ and $\lambda>0$, and suppose $\omap,\omapnn\in H^1_{\rho,\iota}$. For $t>0$ and $M\geq2$, the empirical FD loss $\widehat L_{t,N,M}$ in \cref{eq:df_loss_mean} is unbiased for the FD objective $L_t$, and
\begin{equation*}
\mathbb P\!\left(\lim_{N\to\infty}\widehat L_{t,N,M}=L_t\right)=1,
\qquad
\lim_{t\downarrow0}L_t=L_{\mathrm{Sobolev}}.
\end{equation*}
\end{theorem}
\end{samepage}
At fixed $t$, the first limit follows from the strong law of large numbers applied to the independent group losses $\widehat\ell_{t,M}^{(i)}$, each with mean $L_t$. The second limit follows from the mean-square convergence of the centered FD to the weak directional derivative in \cref{lem:ou_consistency}. The proof is given in \cref{app:proof_general_consistency}.

\subsection{Derivative Smoothing}\label{subsec:derivative_smoothing}
We now examine the derivative term of the FD objective $L_t$ at fixed $t>0$. Let $\calP_s$ denote the OU semigroup
\begin{equation*}
(\calP_s\omap)(x)\coloneqq\E_{v\sim\gamma}\!\left[\omap\!\left(m+e^{-s}(x-m)+\sqrt{1-e^{-2s}}\,v\right)\right],\qquad s\geq0.
\end{equation*}
Given $x$, each endpoint in \cref{eq:centered_pair_law} follows the OU transition law at time $\tau_t=-\log q_t$. The following theorem shows that, up to a term independent of $\theta$, $L_t$ is the Sobolev objective with $D_{\bbH}\omap$ replaced by $D_{\bbH}(q_t^{-1}\calP_{\tau_t}\omap)$ in the derivative term.

\begin{samepage}
\begin{theorem}[Learning smoothed derivatives]\label{thm:smoothing_effect}
Let $\omap,\omapnn\in H^1_{\rho,\iota}$. There exists a residual $\zeta_t(\omap)\geq0$, independent of $\theta$ and tending to zero as $t\downarrow0$, such that for every $t>0$ and $\lambda>0$,
\begin{equation}\label{eq:population_smoothing}
L_t(\theta;\lambda)=L_{\mathrm{value}}(\theta)
+\lambda\bigl\|D_{\bbH}\omapnn-D_{\bbH}(q_t^{-1}\calP_{\tau_t}\omap)\bigr\|_{L^2_\rho}^2
+\lambda\zeta_t(\omap).
\end{equation}
\end{theorem}
\end{samepage}
The residual $\zeta_t(\omap)$ is the mean-square error left after fitting the best linear response in $v$ for $\rho$-almost every $x$ (\cref{app:proof_gaussian_decomposition}).

\begin{figure}[!htbp]
    \centering
    \input{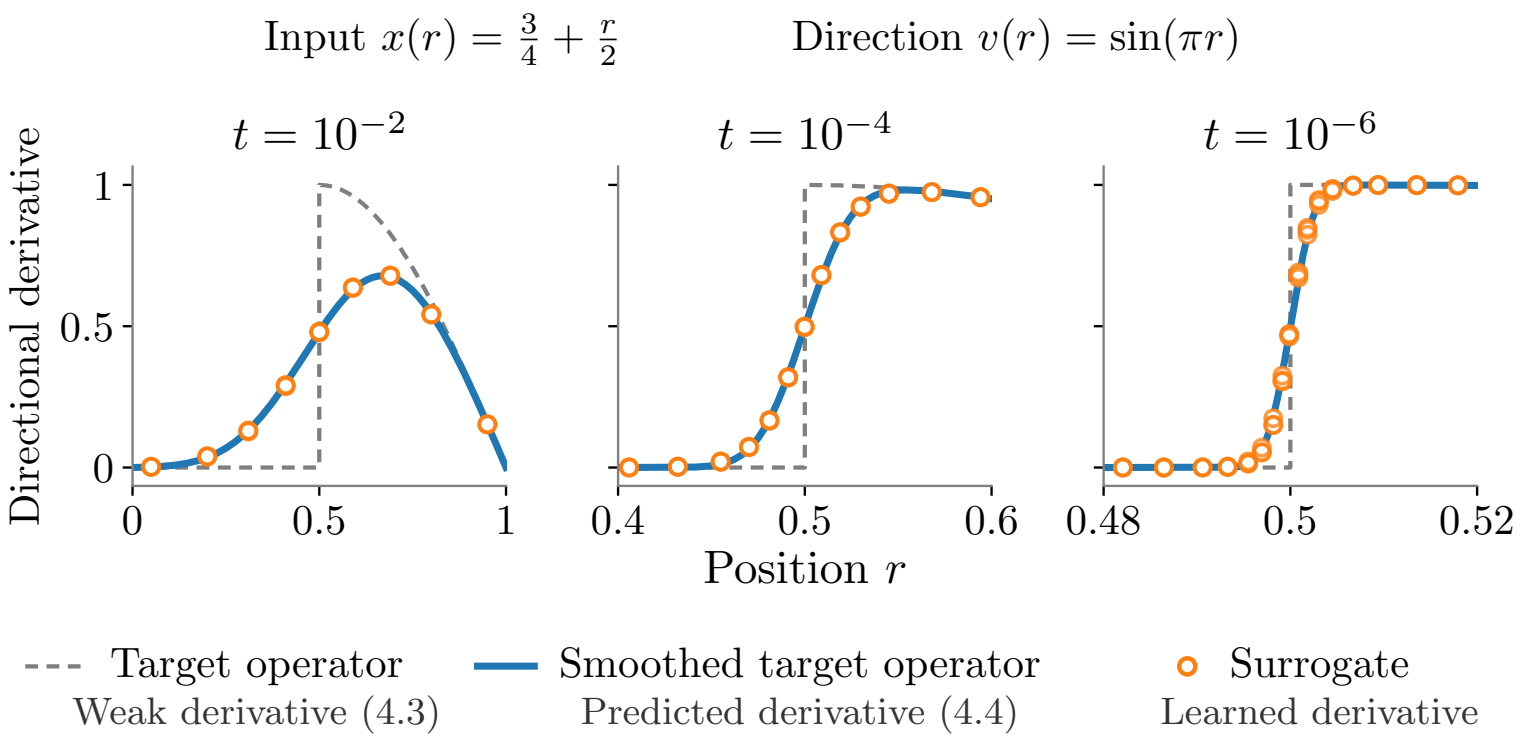}
    \caption{DIOL without derivative data for the threshold operator $\omap(x)[r]=\max\{x(r)-1,0\}$. The circles show the derivative learned with the empirical FD loss \eqref{eq:df_loss_mean}. The solid curve shows the smoothed derivative predicted by \cref{thm:smoothing_effect} for the FD objective \eqref{eq:df_pop_objective}. As $t$ decreases, both approach the weak derivative of the target operator (dashed). 
    }
    \label{fig:threshold}
\end{figure}

\begin{example}[Learning a weakly differentiable operator]\label{ex:threshold}
Consider the threshold operator $\omap:L^2(0,1)\to L^2(0,1)$ and its weak directional derivative
\begin{equation}\label{eq:threshold_weak}
\omap(x)[r]=\max\{x(r)-1,0\},\qquad
\partial_v\omap(x)[r]=\mathbf{1}_{\{x(r)>1\}}\,v(r).
\end{equation}
Since $\omap$ is nowhere Fr\'echet differentiable, the derivative data required by conventional DIOL do not exist. However, our proposed method still applies. For centered Gaussian inputs with unit pointwise variance, the smoothed target operator $\omap_t=q_t^{-1}\calP_{\tau_t}\omap$ in \cref{thm:smoothing_effect} has weak directional derivative
\begin{equation}\label{eq:threshold_smoothed}
\partial_v\omap_t(x)[r]
=\Phi_{\mathrm{std}}\!\left(\frac{2(q_t x(r)-1)}{h_t}\right)v(r)
\qquad\text{for almost every }r\in(0,1),
\end{equation}
where $\Phi_{\mathrm{std}}$ is the standard normal distribution function. For $u\in\bbH$, replacing $v(r)$ by $(\iota u)(r)$ in \eqref{eq:threshold_smoothed} gives $\bigl(D_{\bbH}\omap_t(x)[u]\bigr)[r]$.

To reproduce this numerically, for each $t$ we train a surrogate $\omapnn$ of $\omap$ from $32{,}768$ output pairs using the empirical FD loss \eqref{eq:df_loss_mean} with $M=2$, $\lambda=10$, and input covariance $K(r,s)=e^{-5|r-s|}$. The surrogate is a two-layer Fourier neural operator (FNO) with four hidden channels and four modes per layer. For the pair $(x,v)$ in \cref{fig:threshold}, the derivative of the surrogate $D\omapnn(x)[v]$ closely matches the weak directional derivative $\partial_v\omap_t(x)$ in \eqref{eq:threshold_smoothed}. 
\end{example}

\subsection{Convergence Rate}\label{subsec:convergence_rate}
We next quantify the error in approximating the Sobolev objective by the empirical FD loss. Two weak derivatives of each operator suffice for an $O(h_t^2)$ bound on the population bias $|L_t-L_{\mathrm{Sobolev}}|$. To bound the sampling error in mean square, we also assume fourth moments for the values and first derivatives.

\begin{theorem}[Error bound for the empirical finite-difference loss]\label{thm:df_total_error}
Fix $\theta$ and $\lambda>0$, and suppose $\omap,\omapnn\in W^{1,4}_{\rho,\iota}\cap H^2_{\rho,\iota}$. For $N\geq1$ independent groups of $M\geq2$ samples and $t>0$,
\begin{equation}\label{eq:df_total_rate}
\left(\E\left|\widehat L_{t,N,M}(\theta;\lambda)-L_{\mathrm{Sobolev}}(\theta;\lambda)\right|^2\right)^{1/2}
\leq C\bigl(h_t^2+N^{-1/2}\bigr),
\end{equation}
where the expectation is over the base inputs and perturbations in all $N$ groups, and $C$ is independent of $t$, $N$, and $M$.
\end{theorem}
Since $h_t^2\sim4t$ as $t\downarrow0$, the root-mean-square error in \cref{eq:df_total_rate} is $O(t+N^{-1/2})$. The $O(t)$ term bounds the bias of the FD objective relative to the Sobolev objective, and the $O(N^{-1/2})$ term bounds the sampling error from $N$ independent groups. 

\section{Numerical Examples}\label{sec:numerical}
In this section, we evaluate our proposed method for DIOL without derivative data on two benchmark problems:
\begin{enumerate}
    \item Nonlinear reaction--diffusion inverse problem~\cite{cao2025derivative,yao2025difno}: we recover a spatially varying log-diffusivity field from sparse observations of the solution. The field is represented by $4225$ nodal degrees of freedom, resulting in a high-dimensional inverse problem.

    \item Airfoil optimization problem~\cite{palacios2013stanford,economon2016su2}: we minimize pressure drag subject to lift, pitching-moment, and thickness constraints for an airfoil parameterized by $38$ design variables. The flow is inviscid and transonic, with shock-induced drag sensitive to changes in airfoil geometry.
\end{enumerate}
We use the same Fourier neural operator (FNO) 
architecture for both problems, with four layers, $64$ hidden channels, $32$ retained Fourier modes in each spatial direction.  We denote the FNO trained with our method by DIOL-FNO. We train DIOL-FNO with the unsquared relative loss in \cref{rem:training_loss_variants} using $N$ groups with $M=3$ and $t=2.5\times10^{-3}$. Standard FNO uses only the output term of this loss and the same number of training samples ($NM=3N$). Validation and test data are generated separately from the training data. The validation sets contain $512$ groups with $M=3$ ($1536$ input-output pairs) for DIOL-FNO and $1536$ input-output pairs for standard FNO. Each validation set follows the sampling procedure used for the corresponding training set. Both methods are trained for $500$ epochs using Adam with a cosine learning-rate schedule. After each epoch, we evaluate the corresponding loss on the validation set and retain the checkpoint with the lowest validation loss. The test set contains $512$ centered triples generated along random Gaussian directions, with the two perturbed inputs separated by $10^{-3}$. Both output and derivative errors computed via Jacobian--vector product (JVP) are evaluated at the $512$ centers. The reference derivative at each center is computed using the centered finite difference. Additional parameter-sensitivity studies are reported in the supplementary material and support the same qualitative conclusions.

\subsection{Nonlinear reaction-diffusion}\label{subsec:nrd}

\begin{figure}[htbp]
    \centering
    \includegraphics[width=0.8\textwidth]{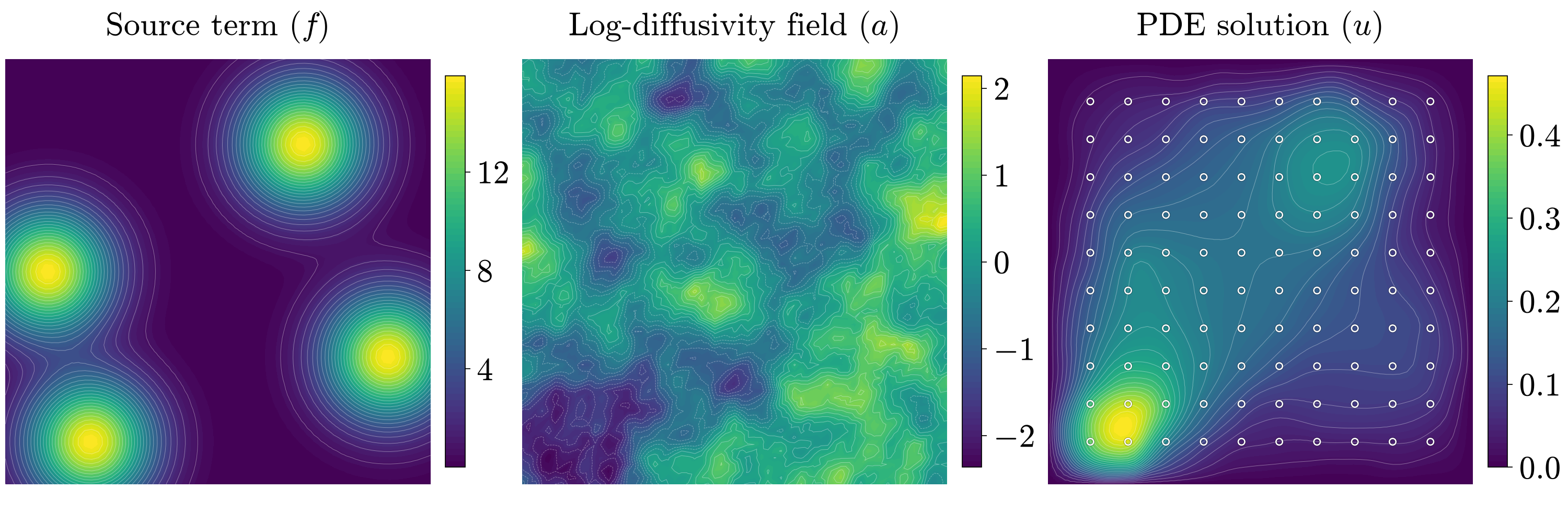}
    \caption{Nonlinear reaction--diffusion problem: the fixed source $f$ (left), a sample of the log-diffusivity field $a$ (center), 
    and the corresponding solution $u$ (right). The markers indicate the $10\times10$ sensor grid.}
    \label{fig:NRD_visualization_sample}
\end{figure}

On $\Omega=(0,1)^2$, we consider~\cite{cao2025derivative,yao2025difno} 
\begin{equation}\label{eq:nrd_pde}
  \begin{aligned}
    -\nabla\cdot\bigl(e^{a(s)}\nabla u(s)\bigr)+u(s)^3&=f(s)
    && s \text{ in }\Omega,\\
    u(s)&=0&& s \text{ on }\partial\Omega.
  \end{aligned}
\end{equation}
The source is fixed across all samples and consists of four Gaussian bumps $f(s)=\sum_{j=1}^{4}(2\pi\sigma_f^2)^{-1}
    \exp\!\left(-(2\sigma_f^2)^{-1}|s-c_j|^2\right)$, with $\sigma_f=0.1$ and centers $c_1=(0.2,0.1)$, $c_2=(0.9,0.3)$, $c_3=(0.1,0.5)$, and $c_4=(0.7,0.8)$; see \cref{fig:NRD_visualization_sample}. We discretize the PDE using uniform linear triangular finite elements with $n_h=65^2=4225$ nodes. 

We assign the log-diffusivity field the centered Gaussian prior
\begin{equation}\label{eq:nrd_prior}
    \mu_0=\mathcal N(0,\calC_0),\qquad
    \calC_0=(\omega \Id-\kappa\Delta)^{-2},\qquad
    \omega=\frac{10}{3},\quad\kappa=\frac1{30}.
\end{equation}
The elliptic operator $\omega \Id -\kappa\Delta$ is equipped with the Robin boundary condition $\kappa\partial_n a+\beta_R a=0$, where $\beta_R=\sqrt{\omega\kappa}/1.42$.

\subsubsection{Operator learning}
\begin{figure}[htbp]
    \centering
        \includegraphics[width=0.8\linewidth]{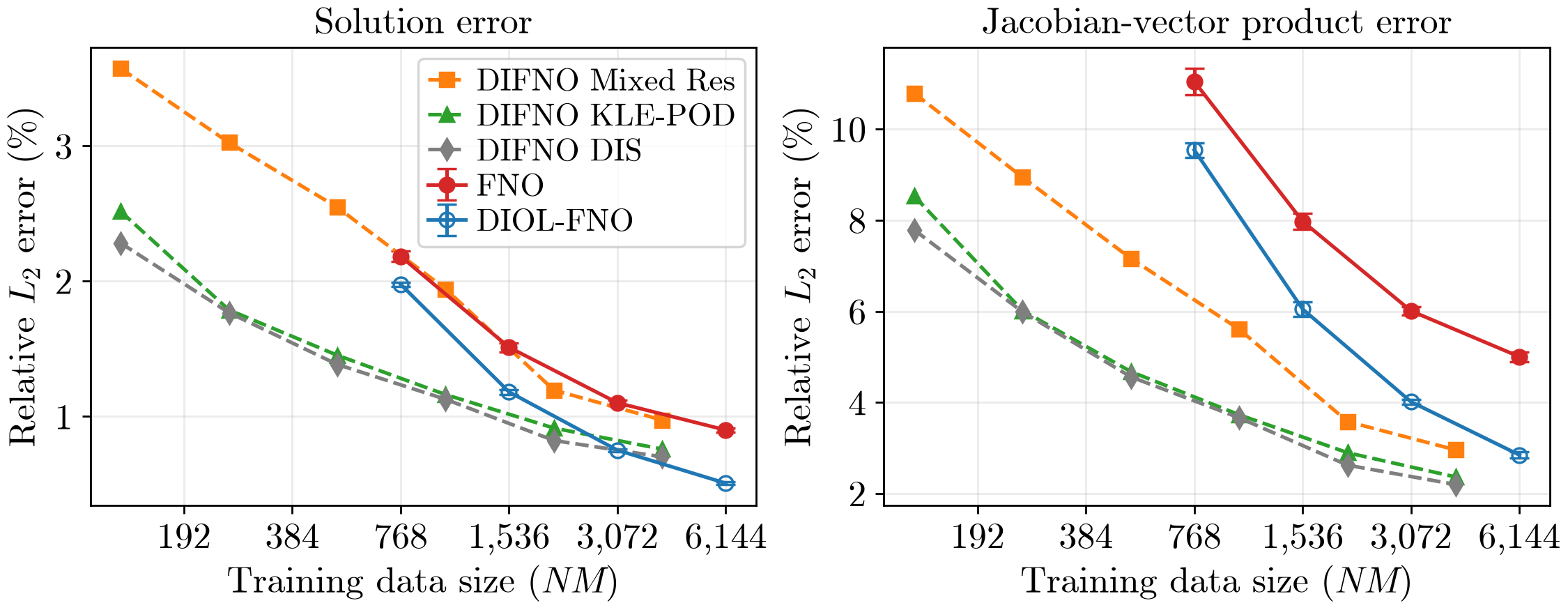}
    \caption{Nonlinear reaction--diffusion problem: relative $L^2$ test errors for the solution (left) and derivative (right) as functions of the total number of training labels $NM$. Markers show the mean over five independent training runs; error bars indicate one standard deviation.}
    \label{fig:NRD_test_error_mean_std}
\end{figure}

We learn the solution operator 
\begin{equation}\label{eq:nrd_solution_operator}
    \omap:a\mapsto u
\end{equation}
which maps the log-diffusivity field $a$ to the corresponding solution $u$. We use $N M$ labeled input-output pairs, with $M=3$ and $N\in\{256,512,1024,2048\}$. For each method and budget for training sample generation, we train five models with independent random initializations. Both methods use the $L^2$ output norm. For DIOL-FNO, we weight the derivative term by $\lambda=1$. \Cref{fig:NRD_test_error_mean_std} shows the mean relative $L^2$ test errors for the solution and derivative across the five training runs, with error bars indicating one standard deviation. We also include the DIFNO results reported in~\cite[Figure~4]{yao2025difno}. DIFNO uses derivative data in addition to input--output pairs for training. Its sample counts therefore reflect different data-generation requirements than those of our method, which uses only target operator evaluations. At large training sample size, our proposed training method achieves accuracy comparable to the reported DIFNO results, without requiring derivative data.

\subsubsection{Inverse problem}

\begin{figure}[htbp]
    \centering
    \includegraphics[width=0.8\textwidth]{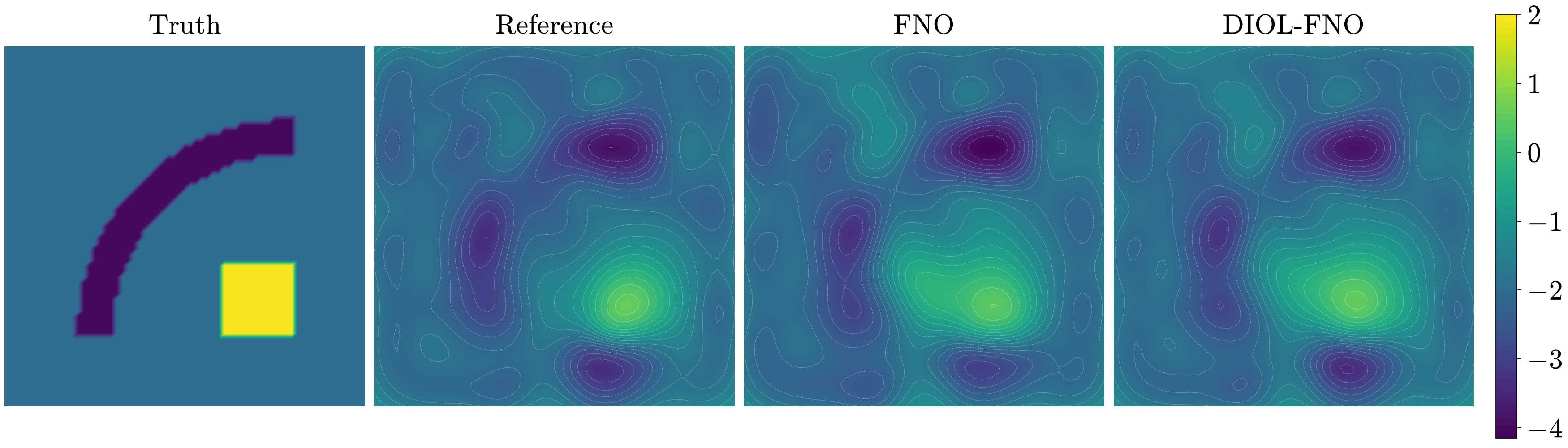}
    \caption{Nonlinear reaction--diffusion inverse problem: the prescribed log-diffusivity field and the regularized least-squares reconstructions obtained using the finite-element solver, the FNO ensemble, and the DIOL-FNO ensemble, from left to right.}
    \label{fig:NRD_inversion}
\end{figure}

We now consider an inverse problem that seeks to recover the log-diffusivity field from noisy, sparse observations of the PDE state. We generate the observations through a prescribed log-diffusivity field $a_\star$ that is out-of-distribution for the surrogate training dataset. We set $a_\star=-2-2\mathbf1_{D_{\mathrm{annulus}}}+4\mathbf1_{D_{\mathrm{square}}}$ with values $-4$ in a quarter-annular inclusion $D_{\mathrm{annulus}}=\{s\in\Omega:0.5\leq|s-(0.8,0.2)|\leq0.6,
    \ s_1\leq0.8,\ s_2\geq0.2\}$, $2$ in a square inclusion $D_{\mathrm{square}}=[0.6,0.8]\times[0.2,0.4]$, and $-2$ in the background; see the leftmost panel of \cref{fig:NRD_inversion}. We extract the observations from the PDE solution at $a_\star$ on a uniformly spaced $10\times10$ sensor grid; at locations $s_{jk}^{\mathrm{obs}}=(0.1+0.8j/9,\,0.1+0.8k/9)$, $j,k=0,\ldots,9$ as shown in \cref{fig:NRD_visualization_sample}. We then add white noise with a 1\% noise level to the extracted observations:
\begin{equation}\label{eq:nrd_observation_data}
\begin{aligned}
    \by_{\mathrm{obs}}&=\calH \omap(a_{\star}) +\bm\eta,
    &\bm\eta&\sim\mathcal N(0,\delta^2 \bbI_{100}),\qquad
    \delta=0.01\|\calH \omap(a_{\star})\|_\infty,
\end{aligned}
\end{equation}
where $\mathcal{H}$ denotes the observation operator. We recover the log-diffusivity by minimizing the regularized least-squares objective
\begin{equation}\label{eq:nrd_map}
    a_{\mathrm{sol}}
    \in
    \operatorname*{arg\,min}_{a\in L^2(\Omega)}
    \left\{ \frac{\|\calH\omap(a)-\by_{\mathrm{obs}}\|_2^2}{2\delta^2}
        +\frac12\|\calC_0^{-1/2}a\|_{L^2(\Omega)}^2
    \right\}.
\end{equation}
The first term in \cref{eq:nrd_map} measures the data misfit, and the second regularizes the log-diffusivity field.

For surrogate-driven inversion, we replace $\omap(a)$ in the data-misfit term by the ensemble prediction $\overline{u}=\frac15\sum_{k=1}^5\omapnn^{(k)}(a)$ of the five independently trained neural operators and retain the same regularization~\cite{lakshminarayanan2017simple}. For each ensemble, we solve the resulting problem from eight random initializations and retain the converged solution with the lowest objective value. \Cref{tab:NRD_inverse} reports the relative $L^2$ errors of the selected surrogate-based inverse solutions with respect to baseline solutions obtained by the PDE model. \Cref{fig:NRD_inversion} compares the observation-generating parameter with the inverse solutions obtained using the PDE model and the two surrogate ensembles at $N=2048$ ($NM=6144$). The DIOL-FNO inverse solution error decreases as the training costs increase and is lower than the FNO error at three of the four budgets.

\begin{remark}
    We emphasize that this inverse problem is designed to be challenging through a small noise level, sparse observation, and an out-of-distribution observation-generating parameter. In particular, a small surrogate error is expected to be significantly amplified in surrogate-driven inverse solutions. This numerical study is designed to focus on testing the performance of various surrogate training methods at different training costs. Achieving lower inverse-solution error at lower surrogate training costs is the hallmark of a superior method.
\end{remark}

\begin{table}[htbp]
  \centering
  \caption{Nonlinear reaction--diffusion inverse problem: relative $L^2$ errors (\%) of surrogate-driven inverse solutions relative to the PDE-driven inverse solution at different training sample sizes $NM$.}
  \label{tab:NRD_inverse}
  \small
  \setlength{\tabcolsep}{4pt}
  \begin{tabular}{@{}lcccc@{}}
    \toprule
    & \multicolumn{4}{c}{Training sample size $(NM)$} \\
    \cmidrule(lr){2-5}
    Method & 768 & 1536 & 3072 & 6144 \\
    \midrule
FNO      & \textbf{21.82} & 22.56 & 15.44 & 14.76 \\
DIOL-FNO & 29.29 & \textbf{18.19} & \textbf{14.97} & \textbf{12.16} \\
    \bottomrule
  \end{tabular}
\end{table}

\subsection{Transonic flow over an airfoil}\label{subsec:transonic_airfoil}

\begin{figure}[htbp]
    \centering
    \includegraphics[width=0.8\textwidth]{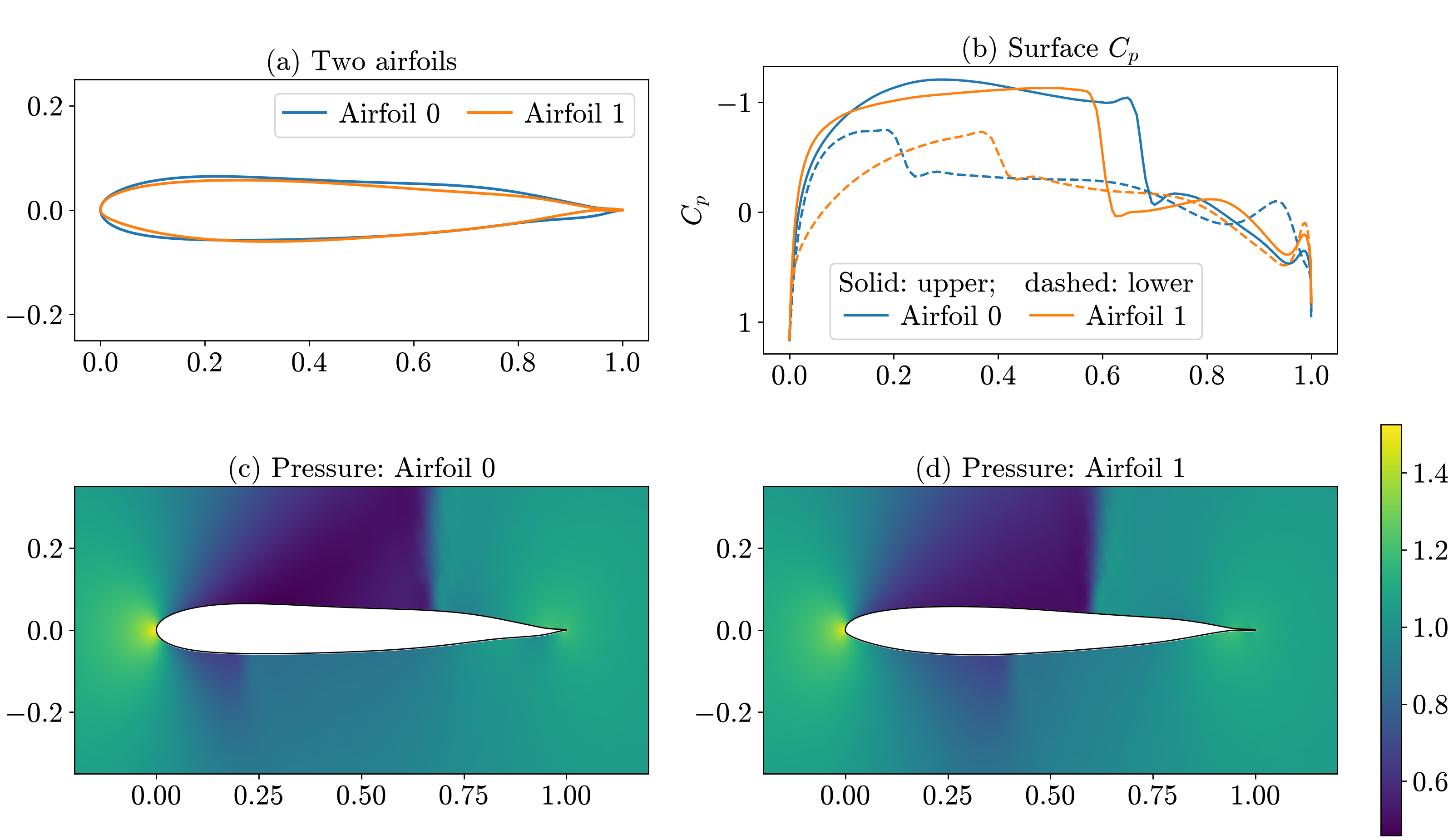}
    \caption{Transonic flow over an airfoil: two sampled geometries, their surface pressure coefficients $C_p$, and the corresponding pressure fields. The abrupt changes in surface pressure indicate shock locations.}
    \label{fig:NACA_visualization_sample}
\end{figure}

We consider steady, inviscid transonic flow governed by the compressible Euler equations,
\begin{align}
\nabla\cdot(\rho\bm{v})=0 \qquad
\nabla\cdot(\rho\bm{v}\otimes\bm{v}+p\bbI)=0\qquad
\nabla\cdot\bigl((E+p)\bm{v}\bigr)=0,
\end{align}
where $\rho$, $\bm{v}$, $p$, and $E$ denote density, velocity, pressure, and total energy per unit volume, respectively. The ideal-gas equation of state is $p=(\gamma_{\rm air}-1)(E-\rho|\bm{v}|^2/2)$, with $\gamma_{\rm air}=1.4$. The freestream Mach number is $0.8$, and the angle of attack is $1.25^\circ$. Under pressure-based nondimensionalization, $\rho_\infty=p_\infty=1$. A no-penetration condition is imposed on the airfoil surface. Under these conditions, shocks form near the airfoil and contribute to pressure drag. We solve the equations using SU2~\cite{economon2016su2} on a circular computational domain of radius $20$. The airfoil chord length is $c=1$. The mesh contains approximately $10\,000$ triangular elements and $200$ airfoil boundary edges. We parameterize the airfoil geometry by perturbing a NACA0012 airfoil using $38$ Hicks--Henne coefficients, with $19$ on each surface:
\begin{equation*}
g_u(s;\boldsymbol{\alpha})
=
g_u^{(0)}(s)
+
\sum_{i=1}^{19}\alpha_i^{u} b_i(s),
\qquad
g_l(s;\boldsymbol{\alpha})
=
g_l^{(0)}(s)
-
\sum_{i=1}^{19}\alpha_i^{l} b_i(s),
\end{equation*}
where $g_u^{(0)}$ and $g_l^{(0)}$ denote the baseline NACA0012 surfaces, and $s\in[0,1]$ is the chordwise coordinate normalized by $c$. The Hicks--Henne basis functions are $b_i(s)=\sin^3\!\bigl(\pi s^{\log(0.5)/\log(c_i)}\bigr)$, with peaks at $c_i=0.05i$, $i=1,\ldots,19$. The design vector is
\[
\boldsymbol{\alpha}
=
\left[
\alpha_1^{l},\ldots,\alpha_{19}^{l},
\alpha_1^{u},\ldots,\alpha_{19}^{u}
\right]^{\mathsf T}
\in\mathbb{R}^{38}.
\]
Positive coefficients displace the corresponding surface outward, allowing smooth changes in thickness and camber. For data generation, the coefficients are sampled uniformly from $[-0.005,0.005]^{38}$. To apply the latent Gaussian perturbation construction, we map $z\sim\mathcal{N}(0,\bbI_{38})$ to the design coefficients through $\boldsymbol{\alpha}=0.005\bigl(2\Phi_{\textrm{std}}(z)-1\bigr)$, where the standard normal cumulative distribution function $\Phi_{\textrm{std}}$ is applied componentwise.

\subsubsection{Operator learning}
\begin{figure}[htbp]
    \centering
        \includegraphics[width=0.8\linewidth]{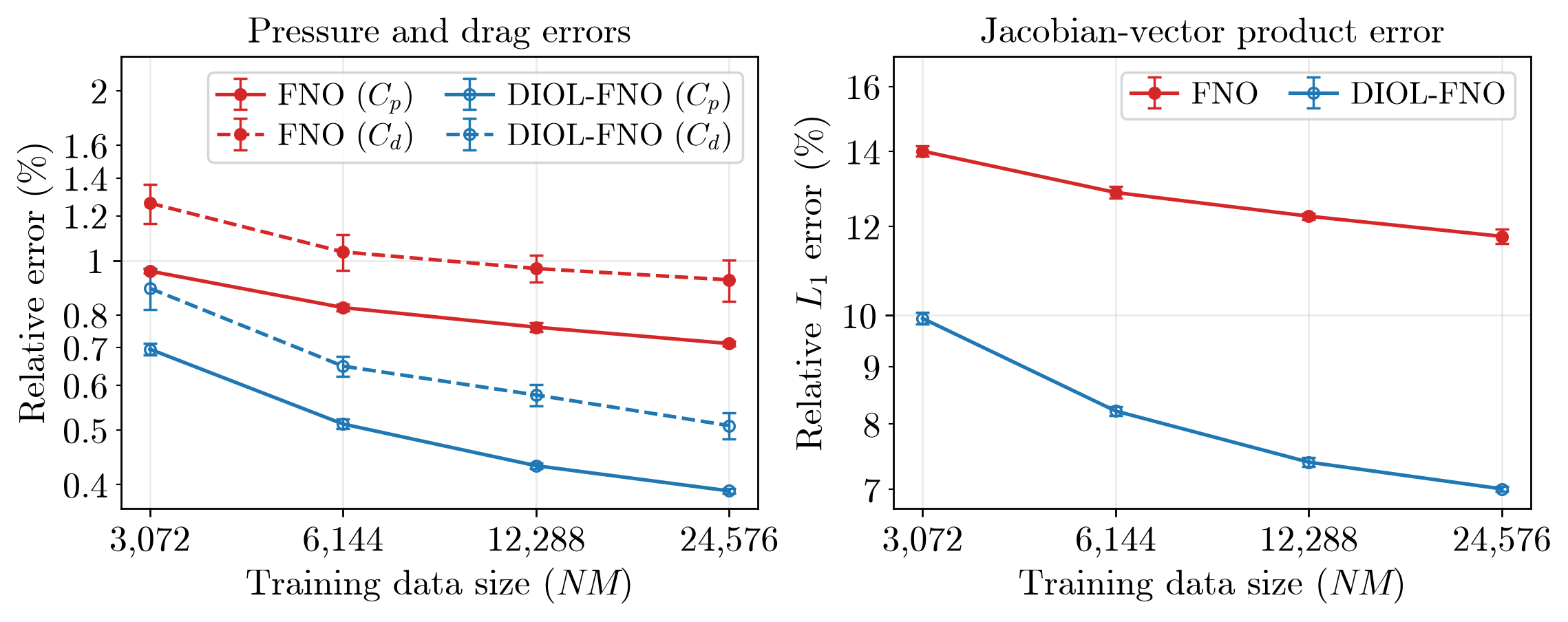}
    \caption{Transonic flow over an airfoil: relative test errors in the pressure coefficient, drag coefficient, and pressure-coefficient Jacobian--vector products as functions of the total number of training labels $N\,M$. Markers denote means over five independent training runs, and error bars indicate one standard deviation.}
    \label{fig:NACA_test_error_mean_std}
\end{figure}

We learn the operator mapping the airfoil surface geometry $g=(g_l,g_u)$ to the surface pressure coefficient:
\begin{equation}
  \omap:g\mapsto C_p=(p-p_\infty)/(\rho_\infty|\bm{v}_\infty|^2/2).
\end{equation}
The drag, lift, and pitching-moment coefficients are obtained by integrating $C_p$ along the airfoil boundary $\Gamma$. For unit chord length $c=1$, these coefficients are
\begin{equation*}
  \begin{aligned}
  C_d =- \int_\Gamma C_p\,\bm{n}\cdot\bm{e}_d\,\mathrm{d}s,
  \quad C_l=- \int_\Gamma C_p\,\bm{n}\cdot\bm{e}_l\,\mathrm{d}s,
  \quad C_{m_z} =- \int_\Gamma
  C_p\bigl[ \bm{x} \times\bm{n}\bigr]\cdot\bm{e}_z\,\mathrm{d}s.
  \end{aligned}
\end{equation*}
Here, $\bm{n}$ is the unit normal pointing from the airfoil into the fluid, $\bm{e}_d=\bm{v}_\infty/|\bm{v}_\infty|$ is the drag-direction unit vector, and $\bm{e}_l=\bm{e}_z\times\bm{e}_d$ is the lift-direction unit vector, with $\bm{e}_z$ normal to the flow plane. We consider $N\in\{1024,2048,4096,8192\}$ and train five models with independent random initializations for each method and training sample size. For DIOL-FNO, we apply the unsquared relative loss to the composite operators $\omap\circ\calT$ and $\omapnn\circ\calT$, using the exact transport derivative $D\calT$ as described in \cref{sec:transport_extension}. We set $\lambda=1$ for DIOL-FNO. Both methods use the surface-weighted $L^1$ norm
\begin{equation}
  \|C_p\|_{1,w}
  \coloneqq \int_{\Gamma}|C_p|\,\mathrm{d}\Gamma  \approx \sum_j w_j|C_{p,j}|,
\end{equation}
where $w_j$ are surface quadrature weights. This choice reflects the surface integrals used to compute aerodynamic forces. We evaluate relative errors in $C_p$ and its Jacobian--vector products using this norm. We also evaluate relative errors in the drag coefficient $C_d$. \Cref{fig:NACA_test_error_mean_std} reports the mean test errors across the five training runs, with error bars indicating one standard deviation. DIOL-FNO achieves lower errors in both pressure-coefficient predictions and Jacobian at every training-label budget considered. In particular, DIOL-FNO trained with $3072$ labels achieves a mean relative pressure-coefficient $L^1$ error of $0.696\%$, compared with $0.712\%$ for FNO trained with $24\,576$ labels. It also yields a lower Jacobian error. Thus, in this comparison, DIOL-FNO achieves better accuracy in both metrics with one-eighth of the training-label budget.

\subsubsection{Design optimization}
We seek an airfoil that minimizes pressure drag subject to lift, pitching-moment, and thickness constraints.
Optimizing based on a single neural operator may favor designs in regions poorly represented in the training data, where surrogate errors can lead to underestimated drag or incorrect predictions of constraint satisfaction.
To limit extrapolation, we restrict optimization to the
coefficient box $[-0.0025,0.0025]^{38}$, which is smaller
than that used for data generation. We use the five independently trained neural operators as a deep ensemble~\cite{lakshminarayanan2017simple}. For $q\in\{d,l,m_z\}$, let $\overline C_q(\boldsymbol{\alpha})=\frac{1}{5}\sum_{k=1}^5 C_q^{(k)}(\boldsymbol{\alpha})$ and $\sigma_q(\boldsymbol{\alpha})=[\frac{1}{4}\sum_{k=1}^5(C_q^{(k)}(\boldsymbol{\alpha})-\overline C_q(\boldsymbol{\alpha}))^2]^{1/2}$ denote the ensemble mean and sample standard deviation. The optimization problem is
\begin{equation}\label{eq:airfoil_risk_optimization}
  \begin{aligned}
    \min_{\boldsymbol{\alpha}\in[-0.0025,0.0025]^{38}}\quad
      &\overline C_d(\boldsymbol{\alpha})+3\sigma_d(\boldsymbol{\alpha}),\\
    \text{subject to}\quad
      &\overline C_l(\boldsymbol{\alpha})-3\sigma_l(\boldsymbol{\alpha})\geq0.327,\, \overline C_{m_z}(\boldsymbol{\alpha})-3\sigma_{m_z}(\boldsymbol{\alpha})\geq0,\,
        d_{\max}(\boldsymbol{\alpha})\geq0.12.
  \end{aligned}
\end{equation}
Here $0.327$ is the NACA 0012 lift coefficient and $d_{\max}=\max_s(g_u(s)-g_l(s))$ is the maximum thickness. We use three standard deviations to penalize ensemble disagreement in the drag objective and tighten the lift and moment constraints. Because the problem is nonconvex, we start from eight random designs and select the feasible design with the lowest drag verified by SU2.

\begin{figure}[htbp]
    \centering
    \includegraphics[width=0.8\textwidth]{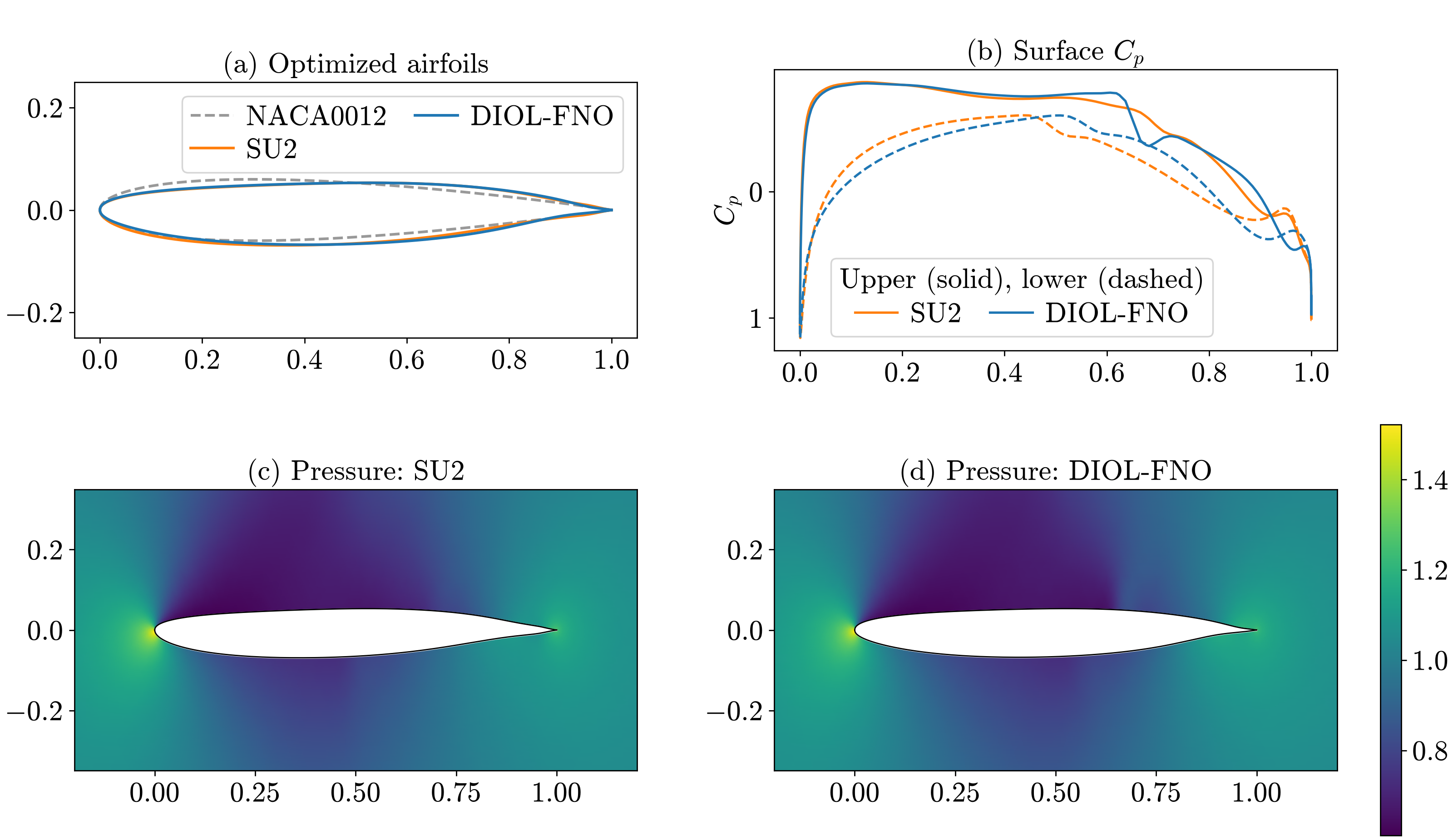}
    \caption{Transonic airfoil optimization: comparison of the NACA0012 baseline with the geometries obtained by PDE-based and DIOL-FNO-based optimization, and pressure fields for the two optimized designs.}
    \label{fig:NACA_optimization}
\end{figure}

\Cref{tab:airfoil_optimization} summarizes the optimization results. 
DIOL-FNO achieves lower verified drag than FNO at every
training-label budget considered. With $24576$ training labels, it achieves $C_d=1.55\times10^{-3}$, substantially below both the NACA0012 baseline, $(C_d=2.148\times10^{-2})$, 
and the best design in the training data, $(C_d=5.756\times10^{-3})$.
However, this value remains above 
$C_d = 1.365\times10^{-3}$, obtained by optimization using SU2.
\Cref{fig:NACA_optimization} compares the baseline and optimized geometries and their corresponding pressure fields. 
The optimized airfoils have similar overall shapes, while differences in their pressure fields reflect the sensitivity 
of transonic flow to geometric changes.

\begin{table}[htbp]
  \centering
  \caption{Airfoil optimization using a three-standard-deviation ensemble penalty and eight random initial designs, followed by SU2 verification.
  Each entry gives the SU2-verified coefficients $(10^3 C_d,\,C_l,\,C_{m_z})$
  for the best feasible design among eight starts. Boldface indicates the
  lower drag at each training budget.}
  \label{tab:airfoil_optimization}
  \small
  \setlength{\tabcolsep}{4pt}
  \resizebox{0.95\linewidth}{!}{%
  \begin{tabular}{@{}lcccc@{}}
    \toprule
    & \multicolumn{4}{c}{Training labels $(NM)$} \\
    \cmidrule(lr){2-5}
    Method  & 3072 & 6144 & 12288 & 24576 \\
    \midrule
    FNO
      & $(2.31,\,0.336,\,0.043)$
      & $(2.40,\,0.329,\,0.034)$
      & $(2.28,\,0.327,\,0.034)$
      & $(2.10,\,0.337,\,0.030)$ \\
    DIOL-FNO
      & {$(\mathbf{2.07},\,0.346,\,0.055)$}
      & {$(\mathbf{2.19},\,0.328,\,0.040)$}
      & {$(\mathbf{1.58},\,0.333,\,0.034)$}
      & {$(\mathbf{1.55},\,0.336,\,0.028)$} \\
    \bottomrule
  \end{tabular}}
\end{table}

\section{Conclusions}\label{sec:conclusion}
We developed a DIOL method to train surrogate models, such as neural operators, without target derivative data. For Gaussian inputs, we established the stability and consistency of the OU-based finite-difference approximation, even for weakly differentiable target operators. Numerical experiments demonstrated improved prediction and derivative accuracy at matched training budgets, as well as comparable inversion accuracy and drag reduction with substantially fewer training samples than conventional output-only training. Future work will investigate how reliably ensemble disagreement can indicate surrogate errors during optimization.

\section*{Acknowledgments}
The authors used GPT-6.3 (OpenAI) to draft proofs of the centered-difference results, and subsequently verified, simplified, and refined them as theorems in \cref{sec:gaussian_analysis}. GPT-6.3 also assisted with the manuscript's language and presentation and with developing the accompanying software library. GPT-6.3 Astra is used for implementation of the formal verification. The authors take full responsibility for the final manuscript and software.

\section*{Data and code availability}
The scripts for generating the training data and running the numerical experiments are available at
\begin{center}
    \url{https://github.com/Zhengyu-Huang/Derivative-Informed-Operator-Learning}\,.
\end{center}
The \href{https://github.com/Zhengyu-Huang/Derivative-Informed-Operator-Learning/tree/HEAD/verification}{\texttt{verification/}} directory contains the Lean~4 proofs of \cref{lem:ou_consistency,lem:gaussian_representation} and \cref{thm:general_consistency,thm:smoothing_effect,thm:df_total_error}. The guide links each result to its formal statement and explains how to check the proofs with Lean and Mathlib, both at version~4.24.0.

\appendix
\section{Sobolev Derivatives}\label{app:sobolev_details}
In this appendix, we provide additional details on Sobolev (weak) derivatives, their compatibility with classical derivatives, and the use of directional derivatives to measure the derivative error.

\subsection{Sobolev Derivatives by Approximation}\label{subsec:sobolev_spaces}
We take the smooth approximations in \cref{subsec:weak_derivatives_objective} from the class of smooth cylindrical maps denoted by $\scrC(\bbX;\bbY)$. These are finite sums of maps of the form
\begin{equation*}
x\longmapsto\varphi\bigl(\langle x,u_1\rangle_{\bbX},\ldots,\langle x,u_d\rangle_{\bbX}\bigr)\,w,
\end{equation*}
where $u_1,\ldots,u_d\in\bbX$, $w\in\bbY$, and $\varphi\in C_b^\infty(\R^d)$ is smooth and bounded with bounded derivatives of every order.

Write $L^2_\rho(\bbV)=L^2_\rho(\bbX;\bbV)$, identifying maps that agree $\rho$-almost everywhere. The uniqueness assumption in \cref{subsec:weak_derivatives_objective} is called \emph{closability}. By linearity, it suffices to consider approximations to the zero map. If $\calF_n\in\scrC(\bbX;\bbY)$ converges to zero in $L^2_\rho(\bbY)$ and $D\calF_n\,\iota$ converges in $L^2_\rho(\HS(\bbH,\bbY))$, the derivative limit must also be zero.

For non-Gaussian inputs, Da Prato and Lunardi~\cite[Proposition~2.3 and Section~5.2]{daprato2021bv} give a sufficient condition for scalar functions and verify it for a class of product measures. Scalar closability implies closability for $\bbY$-valued maps by applying the criterion to each component in an orthonormal basis of $\bbY$.

\subsection{Compatibility with Classical Derivatives}
We consider the following assumption that allows us to use the classical derivative in \cref{eq:sobolev_objective} when it agrees with the weak derivative along $\bbH$.

\begin{assumption}[Compatibility]\label{ass:evaluated_derivatives}
Let $\calF\in H^1_{\rho,\iota}(\bbX;\bbY)$ and fix a measurable representative, also denoted by $\calF$. Assume that this representative is Fr\'echet differentiable $\rho$-almost everywhere and satisfies
\begin{equation*}
D_{\bbH}\calF(x)=D\calF(x)\iota
\qquad\text{for $\rho$-almost every $x$}.
\end{equation*}
We also assume that the derivative action $(x,v)\mapsto D\calF(x)[v]$, extended by zero wherever $\calF$ is not Fr\'echet differentiable, is jointly measurable on $\bbX\times\bbX$.
\end{assumption}

\subsection{Gaussian Directional Derivatives}\label{app:proof_gaussian_representation}
Let $x\sim\rho$ and $v\sim\gamma=\mathcal N(0,\iota\iota^*)$ be independent, and assume the closability condition of \cref{subsec:sobolev_spaces}.

\begin{lemma}[Gaussian Representation]\label{lem:gaussian_representation}
Let $\calF_n\in\scrC(\bbX;\bbY)$ converge to $\calF$ in $H^1_{\rho,\iota}(\bbX;\bbY)$. Then $D\calF_n(x)[v]$ converges in $L^2_{\rho\otimes\gamma}(\bbX\times\bbX;\bbY)$ to a limit $\partial_v\calF(x)$ that is independent of the approximating sequence. This weak directional derivative satisfies
\begin{equation}\label{eq:weak_gaussian_isometry}
\E_{(x,v)\sim\rho\otimes\gamma}\|\partial_v\calF(x)\|_{\bbY}^2
=
\|D_{\bbH}\calF\|_{L^2_\rho(\HS(\bbH,\bbY))}^2.
\end{equation}
If $\calF$ satisfies \cref{ass:evaluated_derivatives}, then $\partial_v\calF(x)=D\calF(x)[v]$ for $(\rho\otimes\gamma)$-almost every $(x,v)$.
\end{lemma}

\begin{proof}
For a bounded linear map $\calA:\bbX\to\bbY$, expand $\calA v$ in an orthonormal basis $(b_j)$ of $\bbY$. The covariance of $v$ and Parseval's identity in $\bbH$ give
$\E_v\langle b_j,\calA v\rangle^2=\|\iota^*\calA^* b_j\|_{\bbH}^2
=\sum_k\langle b_j,\calA\iota h_k\rangle^2$.
Summing over $j$ and interchanging the nonnegative sums yields
\begin{equation}\label{eq:gaussian_linear_identity}
\E_v\|\calA v\|_{\bbY}^2
=\sum_k\|\calA\iota h_k\|_{\bbY}^2
=\|\calA\iota\|_{\HS(\bbH,\bbY)}^2.
\end{equation}
Thus $\calA\iota\mapsto(v\mapsto\calA v)$ is a linear isometry into $L^2_\gamma(\bbY)$ and extends to the closure of these restrictions. Applied pointwise in $x$, it preserves the $L^p_\rho$ distance between derivative fields. We may therefore use either representation when taking limits. The isometry and its inverse extend by zero on the orthogonal complements of their closed ranges. Both extensions are contractions and commute with weak differentiation by cylindrical approximation. Applying them successively preserves the domain and norm of each higher derivative.

In particular, the images of $D_{\bbH}\calF_n$ converge in $L^2_\rho(L^2_\gamma(\bbY))$, identified with $L^2_{\rho\otimes\gamma}$. Their limit is the image of $D_{\bbH}\calF$, which is unique by closability. This proves \cref{eq:weak_gaussian_isometry} and independence of the approximating sequence. Under \cref{ass:evaluated_derivatives}, the image at almost every $x$ is $v\mapsto D\calF(x)[v]$. Joint measurability and Fubini's theorem give the asserted almost sure equality.
\end{proof}

\section{Proof for Section~\ref{sec:framework}}\label{app:proof_ou_consistency}
Throughout this appendix, $x\sim\rho$ and $v\sim\gamma$ are independent. We write $x_t^\pm=x_t^\pm(x,v)$ for the endpoints in \cref{eq:centered_pair_law}. An unsubscripted $\E$ denotes expectation over all random variables in the expression.

Set $a_t=e^{-2t}$. The endpoints in \cref{eq:centered_pair_law} have cross-covariance $(q_t^2-h_t^2/4)\calC=a_t\calC$, as does the stationary OU pair $(u_0,u_{2t})$. Two distinct samples in \cref{eq:ou_group} have this same cross-covariance because they share a base. All three pairs are Gaussian with marginals $\rho$, so for $j<k$,
$(x^{(i,j)},x^{(i,k)})\ \overset{\mathrm d}{=}\ (x_t^-,x_t^+)\ \overset{\mathrm d}{=}\ (u_0,u_{2t})$.
Taking the rescaled midpoint and normalized difference recovers $(x,v)$ from $(x_t^-,x_t^+)$. For the sampled pair this gives $(\hat{x}^{(i,j,k)},v^{(i,j,k)})\sim\rho\otimes\gamma$, as used in \cref{subsec:pairwise_training}.

\subsection{\texorpdfstring{Differentiating Gaussian Correlations}{Differentiating Gaussian Correlations}}\label{app:gaussian_correlations}
We use the same rotation for the pair of endpoints and for $x$ paired with either endpoint. Set
\begin{equation}\label{eq:gaussian_rotation}
\eta(s)=m+\cos(s)(x-m)+\sin(s)v,\qquad
\eta(\pm\alpha_t)=x_t^\pm,\qquad \alpha_t=\arcsin(h_t/2).
\end{equation}
To study the correlation between operator evaluations at two Gaussian inputs, for $r\in[-1,1]$ set $x_r=\eta(\arccos r)=m+r(x-m)+\sqrt{1-r^2}\,v$. Then $x_r\sim\rho$ and
$\operatorname{Cov}(x,x_r)=r\calC$. For a separable real Hilbert space $\bbV$, define the bilinear form for $\calF,\calU\in L^2_\rho(\bbV)$
\begin{equation*}
B_r(\calF,\calU)
\coloneqq
\E\langle\calF(x),\calU(x_r)\rangle_{\bbV}
=
\E_{(x,v)\sim\rho\otimes\gamma}
\left\langle
\mathcal F(x),
\mathcal U\!\left(m+r(x-m)+\sqrt{1-r^2}\,v\right)
\right\rangle_{\mathbb V}.
\end{equation*}
The joint Gaussian law of two points on the curve depends only on their correlation, so
\begin{equation}\label{eq:rotated_correlation}
\E\langle\calF(\eta(s)),\calU(\eta(u))\rangle_{\bbV}
=B_{\cos(u-s)}(\calF,\calU).
\end{equation}

First suppose that $\calF$ and $\calU$ are smooth cylindrical. We claim that
\begin{equation}\label{eq:gaussian_linear_test}
\E\langle D\calF(x)[v],\calU(\eta(s))\rangle_{\bbV}
=\sin(s)\,B_{\cos s}(D_{\bbH}\calF,D_{\bbH}\calU).
\end{equation}
Take $w\sim\gamma$ independent of $(x,v)$ and rotate $\eta(s)-m$ and $w$ through an angle $u$. Set
\begin{equation*}
y_u=m+\cos(u)(\eta(s)-m)+\sin(u)w,\qquad
z_u=\cos(u)\sin(s)w-\sin(u)v.
\end{equation*}
Given $x$, the coefficients of $(v,w)$ in $y_u$ and $z_u$ are perpendicular. Hence $z_u$ is centered and independent of $y_u$ conditionally on $x$, and $\E\langle D\calF(x)[z_u],\calU(y_u)\rangle=0$. Differentiation at $u=0$ gives
\begin{equation*}
\E\langle D\calF(x)[v],\calU(\eta(s))\rangle
=\sin(s)\,\E\langle D\calF(x)[w],D\calU(\eta(s))[w]\rangle.
\end{equation*}
Both factors are differentiable in mean square by boundedness of the derivatives and finite Gaussian second moments, so we may differentiate their $L^2$ inner product. Averaging over $w$ by polarization of \cref{eq:gaussian_linear_identity} proves \cref{eq:gaussian_linear_test}.

Fix $0<r<1$ and put $u=\arccos r$. In \cref{eq:rotated_correlation}, take $s=u-\arccos r'$ and differentiate with respect to $r'$ at $r'=r$. Since $\eta'(0)=v$ and $\mathrm ds/\mathrm dr'=1/\sin u$ there, \cref{eq:gaussian_linear_test} gives
\begin{equation*}
\frac{\mathrm d}{\mathrm dr} B_r(\calF,\calU)
=\frac{\E\langle D\calF(x)[v],\calU(\eta(u))\rangle}{\sin u}
=B_r(D_{\bbH}\calF,D_{\bbH}\calU).
\end{equation*}
Both correlations are continuous on $[0,1]$ by dominated convergence. Thus
\begin{equation}\label{eq:correlation_integral}
B_1(\calF,\calU)-B_r(\calF,\calU)
=\int_r^1 B_a(D_{\bbH}\calF,D_{\bbH}\calU)\,\mathrm da.
\end{equation}
Since $|B_r(\calF,\calU)|\leq\|\calF\|_{L^2_\rho}\|\calU\|_{L^2_\rho}$ uniformly in $r$, smooth approximation in $H^1_{\rho,\iota}$ gives uniform convergence of both correlations. By \cref{lem:gaussian_representation}, the left side of \cref{eq:gaussian_linear_test} also converges, with $D\calF(x)[v]$ replaced by $\partial_v\calF(x)$. Hence \cref{eq:gaussian_linear_test,eq:correlation_integral} and continuity extend to weak derivatives.

\subsection{\texorpdfstring{Stability and Convergence of Centered Finite Differences}{Stability and Convergence of Centered Finite Differences}}\label{app:fd_convergence}
\begin{proof}[Proof of \cref{lem:ou_consistency}]
For fixed $t>0$, both endpoints have law $\rho$, so changing $\omap$ on a set of $\rho$-measure zero leaves its FD unchanged almost surely. Set $f(r)=B_r(D_{\bbH}\omap,D_{\bbH}\omap)$. Since $(x_t^-,x_t^+)$ has the same law as $(x,x_{a_t})$ and $h_t^2=2(1-a_t)$, expanding the squared FD and applying \cref{eq:correlation_integral} gives
\begin{equation}\label{eq:gaussian_pair_energy}
\|\qc{t}\omap\|_{L^2_{\rho\otimes\gamma}}^2
=\frac{B_1(\omap,\omap)-B_{a_t}(\omap,\omap)}{1-a_t}
=\frac{1}{1-a_t}\int_{a_t}^1 f(r)\,\mathrm dr.
\end{equation}
This proves \cref{eq:main_pair_stability} since $f(r)\leq f(1)=\|D_{\bbH}\omap\|_{L^2_\rho}^2$.

Subtracting \cref{eq:gaussian_linear_test} at $s=\pm\alpha_t$ and using $2\sin\alpha_t=h_t$ and $\cos\alpha_t=q_t$ gives, for $\calF,\omap\in H^1_{\rho,\iota}$,
\begin{equation}\label{eq:fd_mixed}
\E\langle\partial_v\calF(x),(\qc{t}\omap)(x,v)\rangle_{\bbY}
=B_{q_t}(D_{\bbH}\calF,D_{\bbH}\omap).
\end{equation}

Taking $\calF=\omap$ and using \cref{eq:weak_gaussian_isometry,eq:gaussian_pair_energy}, we obtain
\begin{equation}\label{eq:fd_correlation_error}
\|\qc{t}\omap-\partial_v\omap\|_{L^2_{\rho\otimes\gamma}}^2
=\frac{1}{1-a_t}\int_{a_t}^1 f(r)\,\mathrm dr+f(1)-2f(q_t).
\end{equation}
As $t\downarrow0$, both $a_t$ and $q_t$ tend to one. Continuity of $f$ then gives \cref{eq:centered_target_limit}.

If $\omap\in H^2_{\rho,\iota}$, applying \cref{eq:correlation_integral} to $D_{\bbH}\omap$ gives
\begin{equation}\label{eq:derivative_correlation_bound}
0\leq f(1)-f(r)
=\int_r^1 B_u(D_{\bbH}^2\omap,D_{\bbH}^2\omap)\,\mathrm du
\leq(1-r)\|D_{\bbH}^2\omap\|_{L^2_\rho}^2.
\end{equation}
The average in \cref{eq:fd_correlation_error} is at most $f(1)$, so the squared error is at most $2[f(1)-f(q_t)]$. Since $1-q_t=h_t^2/[4(1+q_t)]$, the $L^2$ error is $O(h_t)$.

If $\omap\in H^3_{\rho,\iota}$, we retain the linear term of $f$ at $r=1$ to see the cancellation due to centering. Applying \cref{eq:derivative_correlation_bound} with $D_{\bbH}\omap$ in place of $\omap$ bounds the difference between the integrand and its value at $u=1$ by $(1-u)\|D_{\bbH}^3\omap\|_{L^2_\rho}^2$. Integration gives
\begin{equation*}
\begin{aligned}
f(r)=f(1)-(1-r)\|D_{\bbH}^2\omap\|_{L^2_\rho}^2+R(r),\quad
0\leq R(r)\leq\tfrac12(1-r)^2\|D_{\bbH}^3\omap\|_{L^2_\rho}^2.
\end{aligned}
\end{equation*}
Since $q_t^2=(1+a_t)/2$, the coefficient of $\|D_{\bbH}^2\omap\|_{L^2_\rho}^2$ in \cref{eq:fd_correlation_error} is $2(1-q_t)-(1-a_t)/2=(1-q_t)^2$. Using $R(q_t)\geq0$ and averaging the bound on $R(r)$ gives
\begin{equation*}
\|\qc{t}\omap-\partial_v\omap\|_{L^2_{\rho\otimes\gamma}}^2
\leq (1-q_t)^2\|D_{\bbH}^2\omap\|_{L^2_\rho}^2
+\frac{h_t^4}{24}\|D_{\bbH}^3\omap\|_{L^2_\rho}^2.
\end{equation*}
Taking square roots gives the $O(h_t^2)$ rate.
\end{proof}

\section{Proofs for Section~\ref{sec:gaussian_analysis}}\label{app:proof_general_theory}
In the population expectations below, $x\sim\rho$ and $v\sim\gamma$ are independent, and $x_t^\pm=x_t^\pm(x,v)$ are the endpoints in \cref{eq:centered_pair_law}.

\subsection{Empirical and Population Consistency}\label{app:proof_general_consistency}
\begin{proof}[Proof of \cref{thm:general_consistency}]
Fix $t>0$ and $M\geq2$. Each input has law $\rho$ and each recovered pair has law $\rho\otimes\gamma$ by \cref{subsec:pairwise_training}. Taking expectations term by term in \cref{eq:df_loss_pointwise} gives $\E[\widehat\ell_{t,M}^{(i)}]=L_t<\infty$ by \cref{lem:ou_consistency,lem:gaussian_representation}. Thus $\widehat L_{t,N,M}$ is unbiased, regardless of dependence within a group. The group losses are independent and identically distributed, so their average converges to $L_t$ almost surely by the strong law of large numbers.

As $t\downarrow0$, \cref{lem:ou_consistency} gives $(\qc{t}\omap)(x,v)\to\partial_v\omap(x)$ in mean square. Subtracting $\partial_v\omapnn(x)$ preserves this convergence. Hence the derivative term in \cref{eq:df_pop_objective} tends to
\begin{equation*}
\lambda\E_{(x,v)\sim\rho\otimes\gamma}\|\partial_v\omap(x)-\partial_v\omapnn(x)\|_{\bbY}^2
=\lambda\|D_{\bbH}(\omap-\omapnn)\|_{L^2_\rho}^2
\end{equation*}
by \cref{eq:weak_gaussian_isometry}. Adding the output term $L_{\mathrm{value}}(\theta)$ gives the Sobolev objective $L_{\mathrm{Sobolev}}(\theta;\lambda)$.
\end{proof}

\subsection{Derivative of the Smoothed Target Operator}\label{app:proof_gaussian_decomposition}
\begin{proof}[Proof of \cref{thm:smoothing_effect}]
Fix $t>0$ and set $\omap_t=q_t^{-1}\calP_{\tau_t}\omap$. We first show that
\begin{equation}\label{eq:smoothed_gradient}
D_{\bbH}\omap_t=\calP_{\tau_t}D_{\bbH}\omap.
\end{equation}
For smooth cylindrical $\omap$, fix $v$ and put $\calS_{t,v}x=m+q_t(x-m)+(h_t/2)v$. Then $\omap\circ \calS_{t,v}$ is smooth cylindrical and its derivative along $\bbH$ is $q_t(D_{\bbH}\omap)\circ \calS_{t,v}$. The graph of the weak derivative is a closed linear subspace of the product of the two $L^2_\rho$ spaces. Averaging these pairs over $v$ leaves them in the graph, as is seen by testing against any continuous linear functional vanishing on it and applying Fubini's theorem. Dividing by $q_t$ proves \cref{eq:smoothed_gradient}. Jensen's inequality and stationarity make $\calP_{\tau_t}$ a contraction on both spaces, so closedness gives the same result by approximation for $\omap\in H^1_{\rho,\iota}$.

By \cref{eq:fd_mixed,eq:smoothed_gradient}, the mixed term with any $\calF\in H^1_{\rho,\iota}$ is
\begin{equation*}
\E\langle \partial_v\calF(x),(\qc{t}\omap)(x,v)\rangle_{\bbY}
=\langle D_{\bbH}\calF,D_{\bbH}\omap_t\rangle_{L^2_\rho}.
\end{equation*}
Expanding the square and using \cref{eq:weak_gaussian_isometry} therefore gives
\begin{align*}
\|\qc{t}\omap-\partial_v\calF\|_{L^2_{\rho\otimes\gamma}}^2
&=\|D_{\bbH}\calF-D_{\bbH}\omap_t\|_{L^2_\rho}^2+\zeta_t(\omap),\quad
\zeta_t(\omap)=\|\qc{t}\omap\|_{L^2_{\rho\otimes\gamma}}^2
-\|D_{\bbH}\omap_t\|_{L^2_\rho}^2.
\end{align*}
Taking $\calF=\omapnn$ proves \cref{eq:population_smoothing}. 
Taking $\calF=\omap_t$ and $\calF=\omap$ gives the lower and upper bounds, respectively, in
\begin{equation*}
0\leq\zeta_t(\omap)\leq\|\qc{t}\omap-\partial_v\omap\|_{L^2_{\rho\otimes\gamma}}^2\longrightarrow0
\end{equation*}
where the convergence follows from  \cref{lem:ou_consistency}.

Finally, we establish the best linear response interpretation, we replace $D\calF(x)[v]$ in the rotation argument for \cref{eq:gaussian_linear_test} by $\mathbf{1}_E(x)\calA v$, for measurable $E$ and bounded linear $\calA:\bbX\to\bbY$. Only $v$ varies in this factor. Subtracting at $\pm\alpha_t$ and passing to the limit by approximation shows that $(\qc{t}\omap)(x,v)-\partial_v\omap_t(x)$ is orthogonal to $\mathbf{1}_E(x)\calA v$. Since $E$ is arbitrary, orthogonality to $\calA v$ holds in $L^2_\gamma$ for almost every $x$. By separability this holds simultaneously for the closed span of these responses. As $\partial_v\omap_t(x)$ belongs to this span by \cref{lem:gaussian_representation}, it is the orthogonal projection of $(\qc{t}\omap)(x,\cdot)$.
\end{proof}

\subsection{Approximation and Sampling Error}\label{app:proof_gaussian_rate}\label{app:proof_df_total_error}
\begin{proof}[Proof of \cref{thm:df_total_error}]
We first bound the population bias. In the difference $L_t-L_{\mathrm{Sobolev}}$, the output term and the squared norm of the surrogate derivative cancel. With $f(r)=B_r(D_{\bbH}\omap,D_{\bbH}\omap)$ as in \cref{app:fd_convergence}, let
\begin{equation}\label{eq:fd_energy_deficit}
\Delta_t=\|D_{\bbH}\omap\|_{L^2_\rho}^2-\|\qc{t}\omap\|_{L^2_{\rho\otimes\gamma}}^2
=\frac{1}{1-a_t}\int_{a_t}^1\bigl[f(1)-f(r)\bigr]\,\mathrm dr,
\end{equation}
where the last equality follows from \cref{eq:gaussian_pair_energy}. For the mixed term we use \cref{eq:fd_mixed} and then \cref{eq:correlation_integral} to obtain
\begin{equation*}
\begin{aligned}
\frac{L_t-L_{\mathrm{Sobolev}}}{\lambda}
&=-\Delta_t+2\bigl[B_1(D_{\bbH}\omapnn,D_{\bbH}\omap)-B_{q_t}(D_{\bbH}\omapnn,D_{\bbH}\omap)\bigr]\\
&=-\Delta_t+2\int_{q_t}^1 B_r(D_{\bbH}^2\omapnn,D_{\bbH}^2\omap)\,\mathrm dr.
\end{aligned}
\end{equation*}
Averaging \cref{eq:derivative_correlation_bound} gives $0\leq\Delta_t\leq(h_t^2/4)\|D_{\bbH}^2\omap\|_{L^2_\rho}^2$. Cauchy--Schwarz bounds the integral, so
\begin{equation*}
\frac{|L_t-L_{\mathrm{Sobolev}}|}{\lambda}
\leq\frac{h_t^2}{4}\|D_{\bbH}^2\omap\|_{L^2_\rho}^2
+2(1-q_t)\|D_{\bbH}^2\omapnn\|_{L^2_\rho}\|D_{\bbH}^2\omap\|_{L^2_\rho}.
\end{equation*}
Since $1-q_t=h_t^2/[4(1+q_t)]$, this bounds the bias by a constant times $h_t^2$ for all $t>0$.

To bound the group variance, first consider two independent copies $Y,Z$ of a centered Hilbert-valued Gaussian variable. Their fourth moments are finite by Fernique's theorem. Both $(Y+Z)/\sqrt2$ and $(Z-Y)/\sqrt2$ have the same law as $Y$. Expanding the fourth powers and applying Cauchy--Schwarz gives
\begin{equation*}
8\E\|Y\|^4=\E\bigl[\|Y+Z\|^4+\|Z-Y\|^4\bigr]
\leq4\E\|Y\|^4+12\bigl(\E\|Y\|^2\bigr)^2.
\end{equation*}
Thus $\E\|Y\|^4\leq3(\E\|Y\|^2)^2$.

For smooth cylindrical $\omap$, the input $\eta(s)$ and tangent $\dot\eta(s)$ in \cref{eq:gaussian_rotation} are independent with laws $\rho$ and $\gamma$. Apply the preceding bound to $D\omap(\eta(s))[\dot\eta(s)]$ conditionally on $\eta(s)$ and use \cref{eq:gaussian_linear_identity}. This bounds the $L^4$ norm of the tangent response by $3^{1/4}\|D_{\bbH}\omap\|_{L^4_\rho}$. It is the derivative of $s\mapsto\omap(\eta(s))$ in $L^4$, by dominated convergence using the bounded derivative and the Gaussian fourth moments. The mean value inequality on $[-\alpha_t,\alpha_t]$ gives
\begin{equation*}
\|\qc{t}\omap\|_{L^4_{\rho\otimes\gamma}}
\leq 3^{1/4}\frac{\alpha_t}{\sin\alpha_t}\,\|D_{\bbH}\omap\|_{L^4_\rho}
\leq 3^{1/4}\frac{\pi}{2}\,\|D_{\bbH}\omap\|_{L^4_\rho}.
\end{equation*}
At $s=0$ the tangent bound also controls $\partial_v\omapnn$ for smooth cylindrical $\omapnn$.

For $W^{1,4}_{\rho,\iota}$ approximants, the right sides are uniformly bounded. For fixed $t$, the FDs converge in mean square by the endpoint laws, and the surrogate responses converge in mean square by \cref{lem:gaussian_representation}. Fatou's lemma along almost surely convergent subsequences passes both fourth-moment bounds to the limits. The output error also belongs to $L^4_\rho$. Applying Jensen's inequality to each average in \cref{eq:df_loss_pointwise} now bounds the second moment of the group loss uniformly in $t$ and $M$, allowing dependence among the pairs within a group.

Each group loss $\widehat\ell_{t,M}^{(i)}$ has mean $L_t$ by \cref{thm:general_consistency}. Independence across groups gives the bias--variance identity
$\E\bigl|\widehat L_{t,N,M}-L_{\mathrm{Sobolev}}\bigr|^2
=(L_t-L_{\mathrm{Sobolev}})^2+\frac{1}{N}\operatorname{Var}\!\left(\widehat\ell_{t,M}^{(1)}\right)$.
Inserting the bounds on the bias and the group variance and taking square roots proves \cref{eq:df_total_rate}.
\end{proof}

\Needspace{8\baselineskip}
\section{Supplement Material}\label{app:supplement}
\begingroup
  \let\maketitle\relax
  \let\section\subsection
  \let\subsection\subsubsection
  \let\maincref\cref
  
\maketitle

This supplement provides additional numerical results examining the sampling parameters and the treatment of
non-Gaussian inputs in the numerical examples of the main paper.
The comparisons use the same FNO configuration, training protocol, and test error definitions as \cref{sec:numerical}. We train DIOL-FNO with the unsquared relative loss described in \cref{rem:training_loss_variants} and standard FNO with only the output term.
Errors are reported as percentages, with means and one standard
deviation across five independent training runs.

\section{Sensitivity to the sampling parameters}
\label{sec:supp_sampling_sensitivity}

We examine the group size $M$ and OU perturbation scale $t$ using
the nonlinear reaction--diffusion problem in \cref{subsec:nrd}.
The reference configuration is $M=3$ and $t=2.5\times10^{-3}$.
All comparisons use the same training-label budgets
$NM\in\{768,1536,3072,6144\}$ and evaluate relative $L^2$ errors
in the solution and its Jacobian--vector products (JVPs).
Standard FNO provides the output-only baseline at each budget.

\subsection{Group size}
\label{sec:supp_group_size}

With $t=2.5\times10^{-3}$ fixed, we consider $M\in\{2,3,4\}$.
The derivative term in the group loss averages the relative errors over $K_M=M(M-1)/2$ pairs, giving $1$, $3$, and $6$ centered finite differences (FDs) per group, respectively.
At each label budget, the number of independent groups is adjusted
to $N=(NM)/M$. \Cref{tab:supp_group_size} compares the solution and JVP errors
at matched training-label budgets.
The results are relatively insensitive to the choice of $M$,
with all three configurations outperforming standard FNO
across all budgets.
The choice of $M$ involves a trade-off between the number
of centered FDs available for derivative supervision and
the number of independent groups, since pairs within a
group are generally dependent.
At the two largest budgets, $M=4$ yields the lowest mean
errors in both quantities, although the improvement over
the reference configuration $M=3$ is modest.

\begin{table}[htbp]
  \centering
  \caption{Sensitivity of DIOL-FNO to the group size $M$ for
the nonlinear reaction--diffusion problem with
$t=2.5\times10^{-3}$. Entries are relative $L^2$ test
errors (\%), reported as the mean $\pm$ one sample
standard deviation over five independent runs.}
  \label{tab:supp_group_size}
  \small
  \setlength{\tabcolsep}{3pt}
  \begin{tabular}{@{}llcccc@{}}
    \toprule
    & & \multicolumn{4}{c}{Training labels $(NM)$} \\
    \cmidrule(lr){3-6}
    Method & Quantity & 768 & 1536 & 3072 & 6144 \\
    \midrule
    FNO & Solution & $2.184\pm0.040$ & $1.511\pm0.034$ & $1.101\pm0.022$ & $0.900\pm0.017$ \\
        & JVP      & $11.045\pm0.288$ & $7.974\pm0.176$ & $6.008\pm0.097$ & $5.003\pm0.106$ \\
    \midrule
    DIOL-FNO, $M=2$ & Solution & $1.943\pm0.017$ & $1.192\pm0.012$ & $0.777\pm0.015$ & $0.538\pm0.009$ \\
                    & JVP      & $9.539\pm0.178$ & $6.180\pm0.099$ & $4.179\pm0.088$ & $2.996\pm0.045$ \\
    DIOL-FNO, $M=3$ & Solution & $1.977\pm0.014$ & $1.182\pm0.017$ & $0.751\pm0.010$ & $0.507\pm0.010$ \\
                    & JVP      & $9.540\pm0.158$ & $6.047\pm0.165$ & $4.012\pm0.048$ & $2.846\pm0.071$ \\
    DIOL-FNO, $M=4$ & Solution & $1.968\pm0.019$ & $1.205\pm0.012$ & $0.734\pm0.007$ & $0.504\pm0.012$ \\
                    & JVP      & $9.635\pm0.143$ & $6.137\pm0.101$ & $3.957\pm0.071$ & $2.844\pm0.052$ \\
    \bottomrule
  \end{tabular}
\end{table}

\subsection{Perturbation scale}
\label{sec:supp_perturbation_scale}

With $M=3$ fixed, we consider
$t\in\{2.5\times10^{-4},2.5\times10^{-3},2.5\times10^{-2}\}$
at the same four training-label budgets.
The corresponding chord scales are
$h_t\approx0.03162$, $0.09988$, and $0.31232$, respectively.
\Cref{tab:supp_perturbation_scale} shows that DIOL-FNO is
relatively insensitive to the choice of $t$ over the range
considered.
The two smaller perturbation scales yield nearly identical
solution and JVP errors across all budgets, whereas the
largest scale yields slightly higher errors at the three
larger budgets.
For sufficiently smooth targets, decreasing $t$ reduces
the FD approximation error bound.
However, smaller perturbations increase the correlation
among inputs within each group and can amplify the effect
of numerical solver errors on the FD approximation.

\begin{table}[htbp]
  \centering
  \caption{Sensitivity of DIOL-FNO to the perturbation scale $t$
for the nonlinear reaction--diffusion problem with $M=3$.
Entries are relative $L^2$ test errors (\%), reported as
the mean $\pm$ one sample standard deviation over five
independent runs. The FNO baseline is given in
\cref{tab:supp_group_size}.}
  \label{tab:supp_perturbation_scale}
  \small
  \setlength{\tabcolsep}{4pt}
  \begin{tabular}{@{}llcccc@{}}
    \toprule
    & & \multicolumn{4}{c}{Training labels $(NM)$} \\
    \cmidrule(lr){3-6}
    $t$ & Quantity & 768 & 1536 & 3072 & 6144 \\
    \midrule
    $2.5\times10^{-4}$ & Solution & $1.980\pm0.013$ & $1.183\pm0.015$ & $0.750\pm0.010$ & $0.506\pm0.009$ \\
                       & JVP      & $9.532\pm0.136$ & $6.047\pm0.156$ & $4.005\pm0.043$ & $2.847\pm0.072$ \\
    $2.5\times10^{-3}$ & Solution & $1.977\pm0.014$ & $1.182\pm0.017$ & $0.751\pm0.010$ & $0.507\pm0.010$ \\
                       & JVP      & $9.540\pm0.158$ & $6.047\pm0.165$ & $4.012\pm0.048$ & $2.846\pm0.071$ \\
    $2.5\times10^{-2}$ & Solution & $1.969\pm0.021$ & $1.191\pm0.020$ & $0.764\pm0.013$ & $0.527\pm0.008$ \\
                       & JVP      & $9.559\pm0.146$ & $6.101\pm0.166$ & $4.074\pm0.071$ & $2.922\pm0.051$ \\
    \bottomrule
  \end{tabular}
\end{table}

\section{Transport derivatives for non-Gaussian inputs}
\label{sec:supp_transport_derivatives}
We examine how the accuracy of DIOL-FNO changes when we replace
the exact transport derivative $D\calT$ by the chord approximation
in \cref{eq:transport_fd_direction} using the transonic airfoil problem in \cref{subsec:transonic_airfoil}.
The reference DIOL-FNO algorithm uses the exact transport
derivative as in \cref{alg:ou_training}.
We also consider a variant, denoted by DIOL-FNO (no $D\calT$),
that uses the chord approximation in
\cref{eq:transport_fd_direction},
\begin{equation*}
D(\omapnn\circ\calT)(\hat z^{(i,j,k)})[u^{(i,j,k)}]
\approx
D\omapnn(\hat x^{(i,j,k)})
\left[\frac{x^{(i,k)}-x^{(i,j)}}{h_t}\right].
\end{equation*}

With $M=3$ and $t=2.5\times10^{-3}$ fixed, we consider 
training-label budgets $NM\in\{3072,6144,12288,24576\}$.
At each budget, the two DIOL-FNO algorithms use the same labeled
groups, network architecture, and training settings.
We evaluate relative errors in $C_p$ and its JVPs using
the surface-weighted $L^1$ norm and relative errors in
the drag coefficient $C_d$.
Standard FNO provides the output-only baseline at each budget.
\Cref{tab:supp_transport_loss} compares the three methods
at matched training-label budgets.
Both DIOL-FNO variants outperform standard FNO for all
three quantities across all budgets.
The two variants yield nearly identical test errors,
suggesting that the chord approximation provides a practical
alternative when $D\calT$ is unavailable.

\begin{table}[htbp]
  \centering
  \caption{Sensitivity of DIOL-FNO to the approximation of
  the transport derivative $D\calT$ for the transonic airfoil
  problem with $M=3$ and $t=2.5\times10^{-3}$.
  Entries are relative test errors (\%), reported as the
  mean $\pm$ one sample standard deviation over five
  independent runs.}
  \label{tab:supp_transport_loss}
  \small
  \setlength{\tabcolsep}{2pt}
  \begin{tabular}{@{}llcccc@{}}
    \toprule
    & & \multicolumn{4}{c}{Training labels $(NM)$} \\
    \cmidrule(lr){3-6}
    Method & Quantity & 3072 & 6144 & 12288 & 24576 \\
    \midrule
    FNO & $C_p$ & $0.957\pm0.007$ & $0.825\pm0.011$ & $0.761\pm0.013$ & $0.712\pm0.008$ \\
        & JVP & $14.012\pm0.144$ & $12.871\pm0.152$ & $12.260\pm0.078$ & $11.762\pm0.175$ \\
        & $C_d$ & $1.264\pm0.101$ & $1.035\pm0.075$ & $0.968\pm0.052$ & $0.924\pm0.077$ \\
    \midrule
    DIOL-FNO & $C_p$ & $0.696\pm0.017$ & $0.513\pm0.010$ & $0.432\pm0.004$ & $0.390\pm0.004$ \\
             & JVP & $9.940\pm0.117$ & $8.218\pm0.078$ & $7.399\pm0.066$ & $7.005\pm0.037$ \\
             & $C_d$ & $0.892\pm0.075$ & $0.649\pm0.026$ & $0.577\pm0.025$ & $0.509\pm0.027$ \\
    DIOL-FNO (no $D\calT$)
             & $C_p$ & $0.697\pm0.017$ & $0.512\pm0.008$ & $0.431\pm0.005$ & $0.390\pm0.004$ \\
             & JVP & $9.938\pm0.113$ & $8.203\pm0.094$ & $7.383\pm0.076$ & $6.993\pm0.049$ \\
             & $C_d$ & $0.891\pm0.080$ & $0.637\pm0.029$ & $0.580\pm0.033$ & $0.497\pm0.038$ \\
    \bottomrule
  \end{tabular}
\end{table}

  \FloatBarrier
\endgroup
\phantomsection

\bibliographystyle{siamplain}
\bibliography{references}

@article{economon2016su2,
  title={SU2: An open-source suite for multiphysics simulation and design},
  author={Economon, Thomas D and Palacios, Francisco and Copeland, Sean R and Lukaczyk, Trent W and Alonso, Juan J},
  journal={Aiaa Journal},
  volume={54},
  number={3},
  pages={828--846},
  year={2016},
  publisher={American Institute of Aeronautics and Astronautics}
}

@inproceedings{palacios2013stanford,
  title={Stanford university unstructured (su 2): an open-source integrated computational environment for multi-physics simulation and design},
  author={Palacios, Francisco and Alonso, Juan and Duraisamy, Karthikeyan and Colonno, Michael and Hicken, Jason and Aranake, Aniket and Campos, Alejandro and Copeland, Sean and Economon, Thomas and Lonkar, Amrita and others},
  booktitle={51st AIAA aerospace sciences meeting including the new horizons forum and aerospace exposition},
  pages={287},
  year={2013}
}

@article{kovachki2023neural,
  title   = {Neural Operator: Learning Maps Between Function Spaces with Applications to {PDEs}},
  author  = {Kovachki, Nikola and Li, Zongyi and Liu, Burigede and Azizzadenesheli, Kamyar and Bhattacharya, Kaushik and Stuart, Andrew and Anandkumar, Anima},
  journal = {Journal of Machine Learning Research},
  volume  = {24},
  number  = {89},
  pages   = {1--97},
  year    = {2023}
}

@incollection{kovachki2024operator,
  title   = {Operator Learning: Algorithms and Analysis},
  author  = {Kovachki, Nikola B. and Lanthaler, Samuel and Stuart, Andrew M.},
  booktitle = {Numerical Analysis Meets Machine Learning},
  series  = {Handbook of Numerical Analysis},
  volume  = {25},
  pages   = {419--467},
  publisher = {Elsevier},
  year    = {2024}
}

@inproceedings{li2021fourier,
  title     = {Fourier Neural Operator for Parametric Partial Differential Equations},
  author    = {Li, Zongyi and Kovachki, Nikola and Azizzadenesheli, Kamyar and Liu, Burigede and Bhattacharya, Kaushik and Stuart, Andrew and Anandkumar, Anima},
  booktitle = {International Conference on Learning Representations},
  year      = {2021}
}

@article{wang2021learning,
  title   = {Learning the Solution Operator of Parametric Partial Differential Equations with Physics-Informed {DeepONets}},
  author  = {Wang, Sifan and Wang, Hanwen and Perdikaris, Paris},
  journal = {Science Advances},
  volume  = {7},
  number  = {40},
  pages   = {eabi8605},
  year    = {2021}
}

@article{li2024physics,
  title     = {Physics-Informed Neural Operator for Learning Partial Differential Equations},
  author    = {Li, Zongyi and Zheng, Hongkai and Kovachki, Nikola and Jin, David and Chen, Haoxuan and Liu, Burigede and Azizzadenesheli, Kamyar and Anandkumar, Anima},
  journal   = {ACM/IMS Journal of Data Science},
  volume    = {1},
  number    = {3},
  articleno = {9},
  pages     = {1--27},
  year      = {2024}
}

@article{pidstrigach2024infinite,
  title   = {Infinite-Dimensional Diffusion Models},
  author  = {Pidstrigach, Jakiw and Marzouk, Youssef and Reich, Sebastian and Wang, Sven},
  journal = {Journal of Machine Learning Research},
  volume  = {25},
  number  = {414},
  pages   = {1--52},
  year    = {2024}
}

@article{lim2025score,
  title   = {Score-Based Diffusion Models in Function Space},
  author  = {Lim, Jae Hyun and Kovachki, Nikola B. and Baptista, Ricardo and Beckham, Christopher and Azizzadenesheli, Kamyar and Kossaifi, Jean and Voleti, Vikram and Song, Jiaming and Kreis, Karsten and Kautz, Jan and Pal, Christopher and Vahdat, Arash and Anandkumar, Anima},
  journal = {Journal of Machine Learning Research},
  volume  = {26},
  number  = {158},
  pages   = {1--62},
  year    = {2025}
}

@article{oleary2024dino,
  title   = {{Derivative-Informed Neural Operator}: An Efficient Framework for High-Dimensional Parametric Derivative Learning},
  author  = {O'Leary-Roseberry, Thomas and Chen, Peng and Villa, Umberto and Ghattas, Omar},
  journal = {Journal of Computational Physics},
  volume  = {496},
  pages   = {112555},
  year    = {2024}
}

@inproceedings{qiu2024derivative,
  title     = {Derivative-Enhanced Deep Operator Network},
  author    = {Qiu, Yuan and Bridges, Nolan and Chen, Peng},
  booktitle = {Advances in Neural Information Processing Systems},
  volume    = {37},
  pages     = {20945--20981},
  year      = {2024},
  publisher = {Curran Associates, Inc.}
}

@article{yao2025difno,
  title   = {{Derivative-Informed Fourier Neural Operator}: Universal Approximation and Applications to {PDE}-Constrained Optimization},
  author  = {Yao, Boyuan and Luo, Dingcheng and Cao, Lianghao and Kovachki, Nikola and O'Leary-Roseberry, Thomas and Ghattas, Omar},
  journal = {arXiv preprint arXiv:2512.14086},
  year    = {2025}
}

@article{luo2026dimension,
  title   = {Dimension Reduction for Derivative-Informed Operator Learning: An Analysis of Approximation Errors},
  author  = {Luo, Dingcheng and O'Leary-Roseberry, Thomas and Chen, Peng and Ghattas, Omar},
  journal = {Journal of Machine Learning Research},
  volume  = {27},
  number  = {182},
  pages   = {1--94},
  year    = {2026}
}

@article{luo2025optimization,
  title   = {Efficient {PDE}-Constrained Optimization Under High-Dimensional Uncertainty Using Derivative-Informed Neural Operators},
  author  = {Luo, Dingcheng and O'Leary-Roseberry, Thomas and Chen, Peng and Ghattas, Omar},
  journal = {SIAM Journal on Scientific Computing},
  volume  = {47},
  number  = {4},
  pages   = {C899--C931},
  year    = {2025}
}

@article{cao2025derivative,
  title   = {Derivative-Informed Neural Operator Acceleration of Geometric {MCMC} for Infinite-Dimensional {B}ayesian Inverse Problems},
  author  = {Cao, Lianghao and O'Leary-Roseberry, Thomas and Ghattas, Omar},
  journal = {Journal of Machine Learning Research},
  volume  = {26},
  number  = {78},
  pages   = {1--68},
  year    = {2025}
}

@article{cao2026lazydino,
  title   = {{LazyDINO}: Fast, Scalable, and Efficiently Amortized {B}ayesian Inversion via Structure-Exploiting and Surrogate-Driven Measure Transport},
  author  = {Cao, Lianghao and Chen, Joshua and Brennan, Michael and O'Leary-Roseberry, Thomas and Marzouk, Youssef and Ghattas, Omar},
  journal = {Journal of Machine Learning Research},
  volume  = {27},
  number  = {24},
  pages   = {1--71},
  year    = {2026}
}

@article{go2025accurate,
  title   = {Accurate, Scalable, and Efficient {B}ayesian Optimal Experimental Design with Derivative-Informed Neural Operators},
  author  = {Go, Jinwoo and Chen, Peng},
  journal = {Computer Methods in Applied Mechanics and Engineering},
  volume  = {438},
  pages   = {117845},
  year    = {2025}
}

@article{go2025sequential,
  title   = {Sequential Infinite-Dimensional {B}ayesian Optimal Experimental Design with Derivative-Informed Latent Attention Neural Operator},
  author  = {Go, Jinwoo and Chen, Peng},
  journal = {Journal of Computational Physics},
  volume  = {532},
  pages   = {113976},
  year    = {2025}
}

@article{cotter2013mcmc,
  title   = {{MCMC} Methods for Functions: Modifying Old Algorithms to Make Them Faster},
  author  = {Cotter, S. L. and Roberts, G. O. and Stuart, A. M. and White, D.},
  journal = {Statistical Science},
  volume  = {28},
  number  = {3},
  pages   = {424--446},
  year    = {2013}
}

@book{bogachev1998gaussian,
  title     = {Gaussian Measures},
  author    = {Bogachev, Vladimir I.},
  volume    = {62},
  series    = {Mathematical Surveys and Monographs},
  publisher = {American Mathematical Society},
  year      = {1998},
  doi       = {10.1090/surv/062}
}

@article{bhattacharya2021model,
  title   = {Model Reduction and Neural Networks for Parametric {PDEs}},
  author  = {Bhattacharya, Kaushik and Hosseini, Bamdad and Kovachki, Nikola B. and Stuart, Andrew M.},
  journal = {The SMAI Journal of Computational Mathematics},
  volume  = {7},
  pages   = {121--157},
  year    = {2021}
}

@article{nelsen2021random,
  title   = {The Random Feature Model for Input-Output Maps Between Banach Spaces},
  author  = {Nelsen, Nicholas H. and Stuart, Andrew M.},
  journal = {SIAM Journal on Scientific Computing},
  volume  = {43},
  number  = {5},
  pages   = {A3212--A3243},
  year    = {2021}
}

@inproceedings{czarnecki2017sobolev,
  title     = {Sobolev Training for Neural Networks},
  author    = {Czarnecki, Wojciech M. and Osindero, Simon and Jaderberg, Max and Swirszcz, Grzegorz and Pascanu, Razvan},
  booktitle = {Advances in Neural Information Processing Systems},
  volume    = {30},
  year      = {2017},
  publisher = {Curran Associates, Inc.}
}

@inproceedings{srinivas2018jacobian,
  title     = {Knowledge Transfer with Jacobian Matching},
  author    = {Srinivas, Suraj and Fleuret, Francois},
  booktitle = {Proceedings of the 35th International Conference on Machine Learning},
  series    = {Proceedings of Machine Learning Research},
  volume    = {80},
  pages     = {4723--4731},
  year      = {2018},
  publisher = {PMLR}
}

@article{oleary2022projected,
  title   = {Derivative-Informed Projected Neural Networks for High-Dimensional Parametric Maps Governed by {PDEs}},
  author  = {O'Leary-Roseberry, Thomas and Villa, Umberto and Chen, Peng and Ghattas, Omar},
  journal = {Computer Methods in Applied Mechanics and Engineering},
  volume  = {388},
  pages   = {114199},
  year    = {2022}
}

@article{zahm2020gradient,
  title   = {Gradient-Based Dimension Reduction of Multivariate Vector-Valued Functions},
  author  = {Zahm, Olivier and Constantine, Paul G. and Prieur, Cl{\'e}mentine and Marzouk, Youssef M.},
  journal = {SIAM Journal on Scientific Computing},
  volume  = {42},
  number  = {1},
  pages   = {A534--A558},
  year    = {2020}
}

@article{duchi2015zeroth,
  title   = {Optimal Rates for Zero-Order Convex Optimization: The Power of Two Function Evaluations},
  author  = {Duchi, John C. and Jordan, Michael I. and Wainwright, Martin J. and Wibisono, Andre},
  journal = {IEEE Transactions on Information Theory},
  volume  = {61},
  number  = {5},
  pages   = {2788--2806},
  year    = {2015}
}

@article{nesterov2017random,
  title   = {Random Gradient-Free Minimization of Convex Functions},
  author  = {Nesterov, Yurii and Spokoiny, Vladimir},
  journal = {Foundations of Computational Mathematics},
  volume  = {17},
  number  = {2},
  pages   = {527--566},
  year    = {2017}
}

@inproceedings{kerrigan2023diffusion,
  title     = {Diffusion Generative Models in Infinite Dimensions},
  author    = {Kerrigan, Gavin and Ley, Justin and Smyth, Padhraic},
  booktitle = {Proceedings of the 26th International Conference on Artificial Intelligence and Statistics},
  series    = {Proceedings of Machine Learning Research},
  volume    = {206},
  pages     = {9538--9563},
  year      = {2023},
  publisher = {PMLR}
}

@article{hairer2014spectral,
  title   = {Spectral Gaps for a {Metropolis--Hastings} Algorithm in Infinite Dimensions},
  author  = {Hairer, Martin and Stuart, Andrew M. and Vollmer, Sebastian J.},
  journal = {The Annals of Applied Probability},
  volume  = {24},
  number  = {6},
  pages   = {2455--2490},
  year    = {2014}
}

@article{batlle2024kernel,
title = {Kernel methods are competitive for operator learning},
journal = {Journal of Computational Physics},
volume = {496},
pages = {112549},
year = {2024},
issn = {0021-9991},
author = {Pau Batlle and Matthieu Darcy and Bamdad Hosseini and Houman Owhadi}
}

@article{maas2010malliavin,
  author  = {Maas, Jan},
  title   = {Malliavin Calculus and Decoupling Inequalities in Banach Spaces},
  journal = {Journal of Mathematical Analysis and Applications},
  volume  = {363},
  number  = {2},
  pages   = {383--398},
  year    = {2010}
}

@article{lakshminarayanan2017simple,
  title={Simple and scalable predictive uncertainty estimation using deep ensembles},
  author={Lakshminarayanan, Balaji and Pritzel, Alexander and Blundell, Charles},
  journal={Advances in neural information processing systems},
  volume={30},
  year={2017}
}

@article{daprato2021bv,
  author  = {Da Prato, Giuseppe and Lunardi, Alessandra},
  title   = {{BV} Functions in Hilbert Spaces},
  journal = {Mathematische Annalen},
  volume  = {381},
  pages   = {1653--1722},
  year    = {2021},
  doi     = {10.1007/s00208-020-02037-x}
}

@article{zhu2018bayesian,
  title={Bayesian deep convolutional encoder--decoder networks for surrogate modeling and uncertainty quantification},
  author={Zhu, Yinhao and Zabaras, Nicholas},
  journal={Journal of Computational Physics},
  volume={366},
  pages={415--447},
  year={2018},
  publisher={Elsevier}
}

@article{khoo2019switchnet,
  title={SwitchNet: a neural network model for forward and inverse scattering problems},
  author={Khoo, Yuehaw and Ying, Lexing},
  journal={SIAM Journal on Scientific Computing},
  volume={41},
  number={5},
  pages={A3182--A3201},
  year={2019},
  publisher={SIAM}
}

@article{jin2022mionet,
  title={MIONet: Learning multiple-input operators via tensor product},
  author={Jin, Pengzhan and Meng, Shuai and Lu, Lu},
  journal={SIAM Journal on Scientific Computing},
  volume={44},
  number={6},
  pages={A3490--A3514},
  year={2022},
  publisher={SIAM}
}

@article{lu2021learning,
  title={Learning nonlinear operators via DeepONet based on the universal approximation theorem of operators},
  author={Lu, Lu and Jin, Pengzhan and Pang, Guofei and Zhang, Zhongqiang and Karniadakis, George Em},
  journal={Nature machine intelligence},
  volume={3},
  number={3},
  pages={218--229},
  year={2021},
  publisher={Nature Publishing Group UK London}
}

@article{little2026submesh,
  title={Submesh inner product for projection-based model order reduction with adaptive mesh refinement},
  author={Little, Clayton and Huang, Jeremy and Farhat, Charbel},
  journal={Computer Methods in Applied Mechanics and Engineering},
  volume={461},
  pages={119153},
  year={2026},
  publisher={Elsevier}
}

@article{peherstorfer2016data,
  title={Data-driven operator inference for nonintrusive projection-based model reduction},
  author={Peherstorfer, Benjamin and Willcox, Karen},
  journal={Computer Methods in Applied Mechanics and Engineering},
  volume={306},
  pages={196--215},
  year={2016},
  publisher={Elsevier}
}

@article{schmid2010dynamic,
  title={Dynamic mode decomposition of numerical and experimental data},
  author={Schmid, Peter J},
  journal={Journal of fluid mechanics},
  volume={656},
  pages={5--28},
  year={2010},
  publisher={Cambridge University Press}
}

@article{zeng2025point,
  title={Point cloud neural operator for parametric PDEs on complex and variable geometries},
  author={Zeng, Chenyu and Zhang, Yanshu and Zhou, Jiayi and Wang, Yuhan and Wang, Zilin and Liu, Yuhao and Wu, Lei and Huang, Daniel Zhengyu},
  journal={Computer Methods in Applied Mechanics and Engineering},
  volume={443},
  pages={118022},
  year={2025},
  publisher={Elsevier}
}

@article{han2026geometric,
  title={Geometric Generalization of Neural Operators from Kernel Integral Perspective},
  author={Han, Mingyu and Huang, Daniel Zhengyu and Wang, Yuhan and Zhang, Yanshu and Zhou, Jiayi},
  journal={arXiv preprint arXiv:2602.01498},
  year={2026}
}

@article{huang2026cost,
  title={Cost-Accuracy Trade-offs: Neural Operator vs Classical Numerical Solver},
  author={Huang, Daniel Zhengyu and Stuart, Andrew M},
  journal={arXiv preprint arXiv:2609.24021},
  year={2026}
}

@article{cao2026operator,
title={Operator Barron Regularity for Elliptic Equations and Application to Neural Operator Approximation},
  author={Cao, Shuhao and Guo, Ruchi and  Huang, Daniel Zhengyu and Liu, Na},
  journal={arXiv preprint arXiv:2610.37101},
  year={2026}
}

@article{schwab2026deep,
  title={Deep operator network approximation rates for lipschitz operators},
  author={Schwab, Christoph and Stein, Andreas and Zech, Jakob},
  journal={Analysis and Applications},
  volume={24},
  number={01},
  pages={199--239},
  year={2026},
  publisher={World Scientific}
}

@article{kovachki2021universal,
  title={On universal approximation and error bounds for Fourier neural operators},
  author={Kovachki, Nikola and Lanthaler, Samuel and Mishra, Siddhartha},
  journal={Journal of Machine Learning Research},
  volume={22},
  number={290},
  pages={1--76},
  year={2021}
}

@article{guo2022monte,
  title={Monte Carlo fPINNs: Deep learning method for forward and inverse problems involving high dimensional fractional partial differential equations},
  author={Guo, Ling and Wu, Hao and Yu, Xiaochen and Zhou, Tao},
  journal={Computer Methods in Applied Mechanics and Engineering},
  volume={400},
  pages={115523},
  year={2022},
  publisher={Elsevier}
}

@article{gao2024failure,
  title={Failure-informed adaptive sampling for PINNs, part II: combining with re-sampling and subset simulation},
  author={Gao, Zhiwei and Tang, Tao and Yan, Liang and Zhou, Tao},
  journal={Communications on Applied Mathematics and Computation},
  volume={6},
  number={3},
  pages={1720--1741},
  year={2024},
  publisher={Springer}
}

@article{lanthaler2022error,
  title={Error estimates for deeponets: A deep learning framework in infinite dimensions},
  author={Lanthaler, Samuel and Mishra, Siddhartha and Karniadakis, George E},
  journal={Transactions of Mathematics and its Applications},
  volume={6},
  number={1},
  pages={tnac001},
  year={2022},
  publisher={Oxford University Press}
}

@article{raissi2019physics, title={Physics-informed neural networks: A deep learning framework for solving forward and inverse problems involving nonlinear partial differential equations}, author={Raissi, Maziar and Perdikaris, Paris and Karniadakis, George E}, journal={Journal of Computational physics}, volume={378}, pages={686--707}, year={2019}, publisher={Elsevier} }

@article{li2023fourier,
  title={Fourier neural operator with learned deformations for pdes on general geometries},
  author={Li, Zongyi and Huang, Daniel Zhengyu and Liu, Burigede and Anandkumar, Anima},
  journal={Journal of Machine Learning Research},
  volume={24},
  number={388},
  pages={1--26},
  year={2023}
}

@inproceedings{lingsch2023beyond,
title={Beyond Regular Grids: Fourier-Based Neural Operators on Arbitrary Domains},
author={Levi E. Lingsch and Mike Yan Michelis and Emmanuel de Bezenac and Sirani M. Perera and Robert K. Katzschmann and Siddhartha Mishra},
booktitle={Forty-first International Conference on Machine Learning},
year={2024}
}

@article{hesthaven2018non,
  title={Non-intrusive reduced order modeling of nonlinear problems using neural networks},
  author={Hesthaven, Jan S and Ubbiali, Stefano},
  journal={Journal of Computational Physics},
  volume={363},
  pages={55--78},
  year={2018},
  publisher={Elsevier}
}

@article{chen2022,
  author = {Chen, Jingrun and Chi, Xurong and E, Weinan and Yang, Zhouwang},
  title = {Bridging Traditional and Machine Learning-Based Algorithms for Solving PDEs: The Random Feature Method},
  journal = {Journal of Machine Learning},
  year = {2022},
  volume = {1},
  number = {3},
  pages = {268-298}
}

@article{rahimi2007random,
  title={Random features for large-scale kernel machines},
  author={Rahimi, Ali and Recht, Benjamin},
  journal={Advances in neural information processing systems},
  volume={20},
  year={2007}
}

@article{chaturantabut2010nonlinear,
  title={Nonlinear model reduction via discrete empirical interpolation},
  author={Chaturantabut, Saifon and Sorensen, Danny C},
  journal={SIAM Journal on Scientific Computing},
  volume={32},
  number={5},
  pages={2737--2764},
  year={2010},
  publisher={SIAM}
}

@book{williams2006gaussian,
  title={Gaussian processes for machine learning},
  author={Williams, Christopher KI and Rasmussen, Carl Edward},
  volume={2},
  number={3},
  year={2006},
  publisher={MIT press Cambridge, MA}
}

@article{kennedy2001bayesian,
  title={Bayesian calibration of computer models},
  author={Kennedy, Marc C and O'Hagan, Anthony},
  journal={Journal of the Royal Statistical Society: Series B (Statistical Methodology)},
  volume={63},
  number={3},
  pages={425--464},
  year={2001},
  publisher={Wiley Online Library}
}

@misc{hairer2026stochastic,
  title={Advanced Stochastic Analysis},
  author={Hairer, Martin},
  year={2026},
  howpublished={Lecture notes, May 19},
  url={https://hairer.org/notes/StochasticAnalysisCourse.pdf}
}

@inproceedings{demoura2021lean,
  author    = {de Moura, Leonardo and Ullrich, Sebastian},
  title     = {The {Lean} 4 Theorem Prover and Programming Language},
  booktitle = {Automated Deduction -- {CADE} 28},
  series    = {Lecture Notes in Computer Science},
  volume    = {12699},
  publisher = {Springer},
  year      = {2021},
  pages     = {625--635},
  doi       = {10.1007/978-3-030-79876-5_37}
}

@inproceedings{mathlib2020,
  author    = {{The mathlib Community}},
  title     = {The {Lean} Mathematical Library},
  booktitle = {Proceedings of the 9th {ACM} {SIGPLAN} International Conference on Certified Programs and Proofs},
  publisher = {ACM},
  year      = {2020},
  pages     = {367--381},
  doi       = {10.1145/3372885.3373824}
}

@inproceedings{yang2026sketched,
  author    = {Yang, Xinhan and Lu, Lu and Mou, Shancong},
  title     = {Derivative-Informed Training of Neural Operators On-the-Fly via Sketched Tangent Consistency},
  booktitle = {Advances in Neural Information Processing Systems},
  year      = {2026},
  eprint    = {2609.32797}
}

@misc{defeo2026universal,
  author       = {de Feo, Filippo},
  title        = {Universal Approximation of Nonlinear Operators and Their Derivatives},
  howpublished = {Preprint},
  year         = {2026},
  eprint       = {2605.15285}
}

@misc{gai2026landweber,
  author       = {Gai, Kuo and Iglesias, Marco A. and Lu, Shuai and Werner, Frank},
  title        = {Neural Operator Surrogates for {Landweber} Iteration in Solving Inverse Problems},
  howpublished = {Preprint},
  year         = {2026},
  eprint       = {2611.10865}
}

@article{huang2024operator,
title = {An operator learning perspective on parameter-to-observable maps},
journal = {Foundations of Data Science},
volume = {7},
number = {1},
pages = {163-225},
year = {2025},
issn = {},
author = {Daniel Zhengyu Huang and Nicholas H. Nelsen and Margaret Trautner}
}

@article{liu2026neural,
  title={Neural scaling laws of deep relu and deep operator network: A theoretical study},
  author={Liu, Hao and Zhang, Zecheng and Liao, Wenjing and Schaeffer, Hayden},
  journal={Journal of Machine Learning Research},
  volume={27},
  number={215},
  pages={1--50},
  year={2026}
}
\end{document}